\documentclass[letterpaper]{article} 
\usepackage[preprint]{aaai2027}
\usepackage[hyphens]{url}  
\usepackage{graphicx} 
\usepackage{natbib}  
\usepackage{caption} 
\usepackage{algorithm}
\usepackage{algorithmic}
\usepackage{booktabs}
\usepackage[most]{tcolorbox}
\usepackage{xcolor}
\usepackage{enumitem}
\usepackage{tabularx}
\usepackage{makecell}
\usepackage{array}
\usepackage{microtype}
\usepackage{multirow}
\usepackage{longtable}
\usepackage{bm}
\usepackage{amsmath}
\usepackage{amssymb}
\usepackage{mathtools}
\usepackage{amsthm}

\usepackage[capitalize,noabbrev]{cleveref}

\definecolor{taskorange}{HTML}{F28E2B}
\definecolor{datayellow}{HTML}{EAC435}
\definecolor{instgreen}{HTML}{2CA02C}
\definecolor{diagblue}{HTML}{1F77B4}
\newtcolorbox{promptbox}{
    breakable,
    enhanced jigsaw,
    colback=gray!3,
    colframe=gray!45,
    boxrule=0.4pt,
    arc=2pt,
    left=6pt,
    right=6pt,
    top=6pt,
    bottom=6pt,
    before skip=0.8\baselineskip,
    after skip=0.8\baselineskip,
    parbox=false
}
\newcommand{\placeholder}[2]{\textcolor{#1}{\texttt{\{#2\}}}}
\newcolumntype{C}[1]{>{\centering\arraybackslash}m{#1}}
\newcolumntype{Y}{>{\centering\arraybackslash}X}
\newcolumntype{Z}{>{\raggedright\arraybackslash}X}

\theoremstyle{plain}
\newtheorem{theorem}{Theorem}

\theoremstyle{definition}

\newtheorem{assumption}[theorem]{Assumption}
\theoremstyle{remark}

\title{LIMBO: LLM-Guided Interpretable Mechanism-Calibrated \\ 
Bayesian Optimization}

\author{
    Mingyuan Hou\textsuperscript{\rm 1},
    Qiaozhu Zhai\textsuperscript{\rm 1}\corresponding,
    Wenkai Zhang\textsuperscript{\rm 2},
    Yuhang Zhu\textsuperscript{\rm 3},\\
    Hongbin Pei\textsuperscript{\rm 1},
    Haozhe Li\textsuperscript{\rm 1},
    Xiaohong Guan\textsuperscript{\rm 1,\rm 3}
}

\affiliations{
    \textsuperscript{\rm 1}MOE KLINNS Lab, Xi'an Jiaotong University, China\\
    \textsuperscript{\rm 2}Huawei Noah's Ark Lab\\
    \textsuperscript{\rm 3}Center for Intelligent and Networked Systems and TNLIST, Tsinghua University, China\\
    myhou@stu.xjtu.edu.cn,
    qzzhai@sei.xjtu.edu.cn,
    zhangwenkai5@huawei.com,\\
    zhuyh21@tsinghua.org.cn, peihongbin@xjtu.edu.cn,
    2196113453@stu.xjtu.edu.cn,
    xhguan@xjtu.edu.cn
}

\begin{document}

\maketitle
\thispagestyle{plain}
\begin{abstract}

LLM-assisted Bayesian optimization (BO) has shown promise for accelerating expensive black-box optimization by leveraging semantic and contextual knowledge that standard BO often ignores. 
Existing methods typically use LLMs to propose candidates, initialize the search, or provide preferences, but rarely validate or calibrate hypotheses against observations, potentially leaving hallucinated knowledge to undermine optimization performance and surrogate reliability.
To address these challenges, we propose LIMBO, a BO framework that couples efficient search with \textbf{optimization-oriented interpretability} through a feedback loop: LLM-derived mechanism hypotheses are encoded as human-inspectable basis functions to construct the surrogate and accelerate cold-start search, while observations acquired during BO calibrate the hypotheses that explain high-performing regions, where expert interpretation is most actionable.
LIMBO injects LLM-derived domain knowledge into the surrogate as mechanism basis functions and jointly models these with a residual Gaussian process, allowing observations to assess and adjust the contribution of each proposed mechanism hypothesis.
It further uses the KL divergence between the mechanism-only posterior and the full mechanism-residual posterior as a discrepancy signal to guide sampling toward regions where the mechanism branch and the data-driven surrogate disagree.
After each evaluation, the resulting evidence is fed back to the LLM to revise the mechanisms for the next iteration.
Comprehensive experiments on 6 synthetic benchmarks, hyperparameter optimization tasks, and chemical optimization problems demonstrate that LIMBO improves optimization efficiency and surrogate prediction accuracy in high-performing regions while remaining robust to unreliable LLM-generated mechanism hypotheses.

\end{abstract}

\begin{links}
    \link{Code}{https://github.com/MingyuanHou/LIMBO}
\end{links}

\section{Introduction}
\label{sec:introduction}


Bayesian optimization (BO) is an efficient framework for expensive black-box optimization (BBO), with broad applications in hyperparameter tuning \citep{snoek2012practical,bergstra2011algorithms}, chemical reaction optimization \citep{shields2021bayesian,hase2021olympus}, materials discovery \citep{lookman2019active,kusne2020fly}, and automated experimental design \citep{burger2020mobile,macleod2022self}. 
Despite its sample efficiency, BO still faces a cold-start challenge: when only a few observations are available, the surrogate has insufficient evidence to reliably capture the objective's underlying structure.
Moreover, standard BO typically treats inputs as numerical coordinates and does not natively exploit variable semantics, physical units, experimental context, or search-space descriptions unless they are explicitly encoded.
Large language models (LLMs) offer a way to bridge this semantic gap by extracting candidate hypotheses from task descriptions, domain context, and existing observations, and translating them into prior beliefs about the objective structure \citep{song2024position}.

Recent LLM-assisted BO (LLM4BO) methods have injected LLM knowledge into BO in various forms, including candidate points, initialization points, embeddings, region-level preferences, mean shifts, and natural-language feedback \citep{zheng2026survey}. Although these methods improve cold-start search, they offer limited interpretability: it is often unclear which specific knowledge factors affect the surrogate prediction, which are supported by observations, and which should be downweighted or revised. Moreover, LLM-generated suggestions or mechanism hypotheses may be unreliable or hallucinated \citep{gupta2025llms}; if such outputs are used as hard constraints, fixed priors, or direct candidate proposals without calibration, incorrect knowledge can mislead the optimization process. 
Therefore, the key question is not only how to inject LLM knowledge into BO, but also how to achieve \textbf{optimization-oriented interpretability and posterior-calibrated mechanisms}: identifying and refining data-supported mechanism hypotheses that explain objective behavior in high-performing regions and guide the search.

\begin{figure}[t]
    \centering
    \includegraphics[width=\columnwidth]{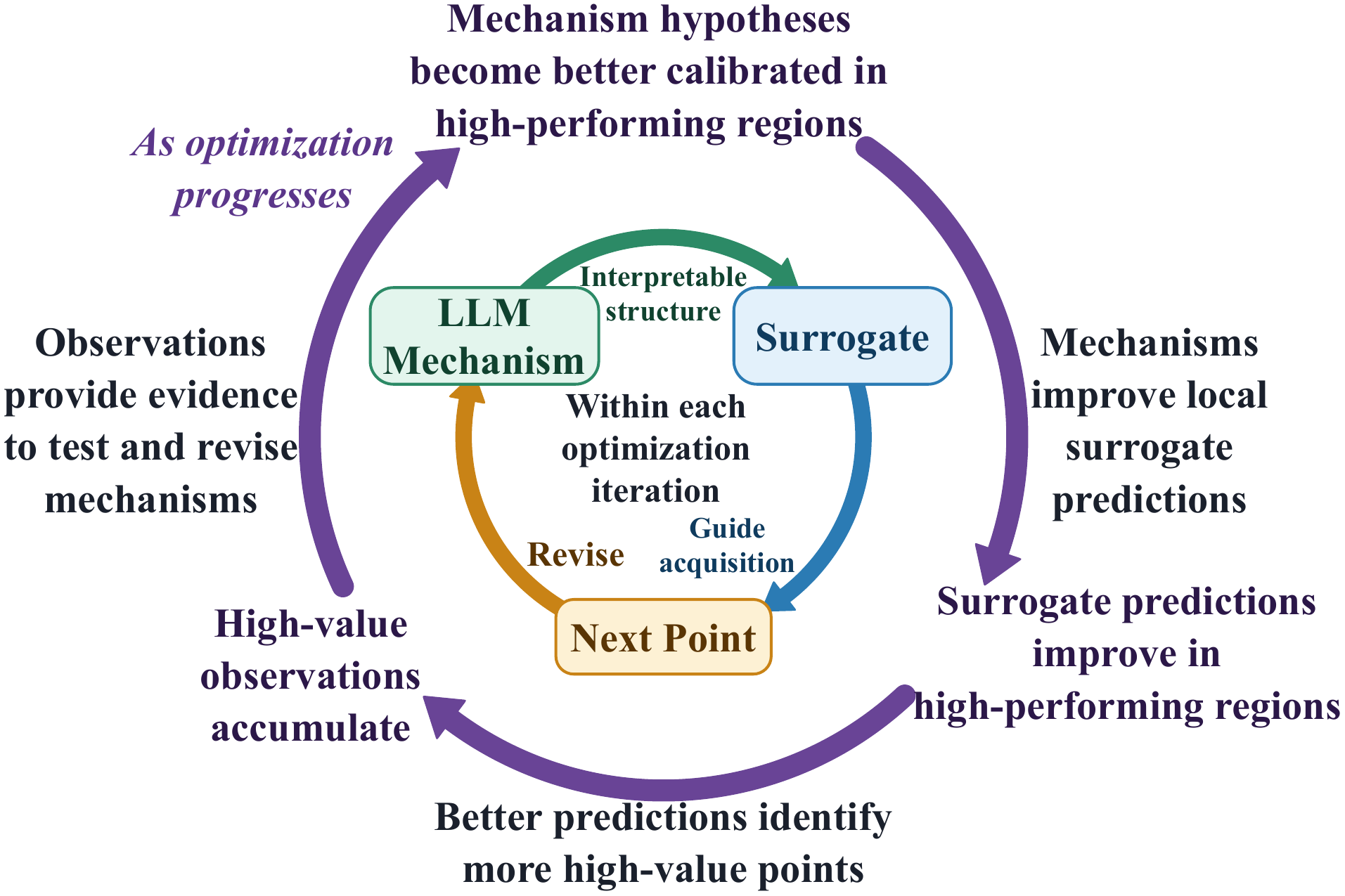}
    \caption{Coupled optimization--interpretability feedback.}
    \label{fig:motivation_loop}
\end{figure}

\textbf{Motivation:} These limitations motivate a feedback view of LLM4BO, in which optimization and interpretability are \textbf{coupled} rather than independent, as illustrated in Figure~\ref{fig:motivation_loop}. Within each optimization iteration (\textbf{inner loop}), LLM-generated mechanism hypotheses provide interpretable structure to the surrogate under limited observations, the surrogate guides the acquisition of new observations, and the resulting evidence is used to revise these hypotheses. Repeated across iterations, this feedback induces an \textbf{outer loop}. As optimization proceeds, high-value observations become increasingly concentrated in high-performing regions. This growing local evidence enables the mechanism hypotheses to be tested, revised, and calibrated more reliably in precisely these regions. The resulting better-calibrated mechanisms, in turn, provide more informative structure for subsequent surrogate modeling and acquisition. 
Consequently, optimization and interpretability improve jointly: mechanism hypotheses accelerate the search when observations are scarce, while accumulating observations progressively improve the reliability of these hypotheses in high-performing regions, which experts are more concerned with than the entire search space. Rather than seeking globally valid mechanisms, LIMBO focuses on interpreting high-performing regions, aligning interpretability with the optimization objective.

To realize this feedback view, we propose \textbf{LIMBO}, an \textbf{L}LM-guided \textbf{I}nterpretable \textbf{M}echanism-calibrated \textbf{B}ayesian \textbf{O}ptimization framework.
LIMBO does not use the LLM as a direct optimizer or assume that LLM-generated mechanisms are correct.
Instead, it converts LLM-derived domain knowledge into explicit \textbf{mechanistic basis functions}, such as temperature-residence-time interaction terms in chemical reaction optimization, and standardizes them after numerical screening.
LIMBO then builds a semi-parametric mechanism-residual GP surrogate, in which a Bayesian linear component learns the contribution of each mechanistic basis function, and a residual GP models the remaining objective structure.
Thus, LLM-generated expressions are treated as learnable, mechanism-inspired hypotheses rather than hard constraints or verified physical mechanisms; their contributions can be tested against newly collected observations, downweighted, and revised during BO.
The model yields two posterior predictions: a \textit{mechanism-only posterior} from the mechanism component alone, and a \textit{full posterior} combining the mechanism component with the residual GP. For acquisition, LIMBO measures the KL divergence between these two posteriors and uses it as a posterior-discrepancy signal.
Large divergence indicates disagreement between the proposed mechanisms and the data-driven surrogate, so observations in these regions provide informative feedback for calibrating the LLM-generated hypotheses.
LIMBO is designed for low-budget BBO problems with meaningful variable semantics and partial domain mechanisms. The main contributions are summarized as follows.\par

\textbf{Optimization-Oriented Interpretability:} We formulate LIMBO as an optimization-interpretability feedback process, where LLM-generated mechanism hypotheses accelerate early search and high-value observations accumulated during BO calibrate these hypotheses to improve interpretability in high-performing regions. \par

\textbf{Mechanism-Calibrated BO via Posterior Discrepancy:} We instantiate this feedback process by encoding LLM-derived knowledge as executable mechanism basis functions and jointly modeling them with a residual GP, enabling posterior inference to adjust the contribution of each proposed mechanism. The KL divergence between the mechanism-only posterior and the full mechanism-residual posterior then serves as a posterior-discrepancy signal, guiding sampling toward regions where new observations can both improve optimization and calibrate mechanism hypotheses.\par

\textbf{Robustness and Efficiency:}  Extensive experiments on synthetic benchmarks, hyperparameter optimization tasks, and chemical optimization problems demonstrate that LIMBO improves optimization efficiency, remains robust to unreliable LLM-generated mechanisms, and achieves more accurate surrogate predictions in high-performing regions.

\begin{figure*}[t]
\centering
\includegraphics[width=\textwidth]{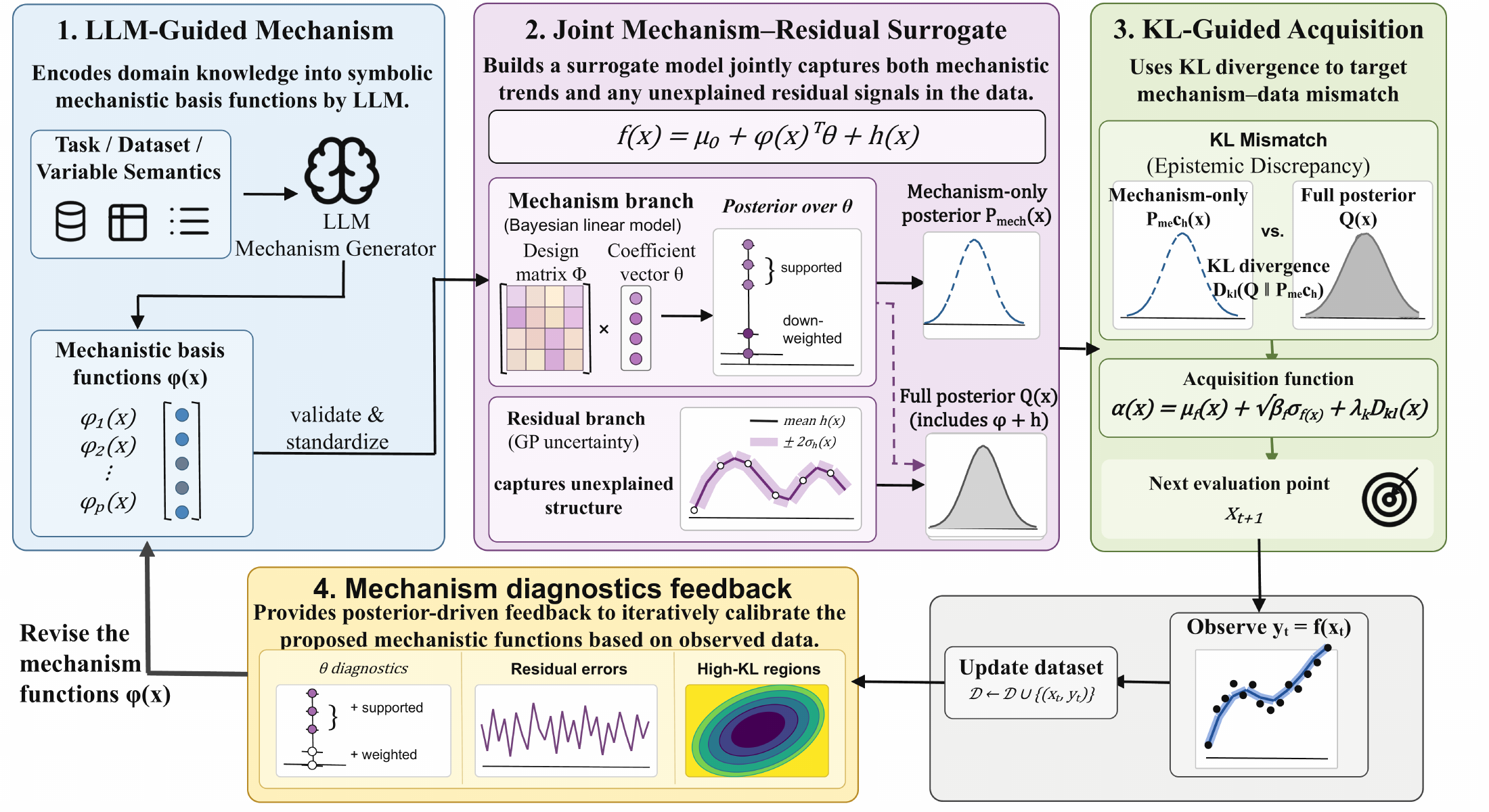}
\caption{
{LIMBO framework workflow.}
An LLM converts task semantics and observations into executable mechanistic basis functions $\Phi(x)$.
LIMBO then builds a joint mechanism-residual surrogate that combines a Bayesian mechanism branch with a residual GP branch.
The KL-guided acquisition function compares the mechanism-only posterior with the full posterior and selects the next evaluation point; after evaluation, the new observation and posterior diagnostics are fed back to the LLM to revise the mechanism hypotheses.
}
\label{fig:work_flow}
\end{figure*}

\section{Related Work}

While BO has been widely applied to real-world tasks, recent work has explored ways to enhance BO with LLMs to leverage semantic and contextual information that standard BO often ignores \citep{song2024position}. According to the role of LLMs in the BO loop, existing LLM4BO studies can be broadly divided into three categories: {candidate generation and search}; {BO component design}; and {prior, preference, or feedback injection}.

First, some methods use LLMs to generate candidate points, initialization points, or search proposals. Representative examples include OPRO and LLAMBO, which use LLMs for prompt-based candidate generation, warm-starting, surrogate-like scoring, or proposal construction \citep{yang2024large,liu2024large}; related work further uses BO-inspired test-time search or learns initialization and sampling strategies from prior BO trajectories \citep{agarwal2025searching,zengscaling,menet2025thompson,meindl2025gptopt}. Second, some methods use LLMs to design or adapt BO components, including acquisition functions, algorithmic variants, surrogate representations, and kernels \citep{aglietti2024funbo,ngo2026adaptive,li2025llamea,rankovic2023bochemian,suwandi2026adaptive}. Third, a closely related direction injects LLM-derived information into BO as priors, preferences, or feedback signals, such as region-level preferences, language feedback, or hypothesis-driven candidate regions \citep{yuanunleashing,kobalczyk2025lilo,cisse2025language}. Diagnostic studies have also reported limitations when LLMs are used directly as closed-loop experimental design agents, motivating hybrid approaches that retain statistically grounded BO updates while using LLMs as auxiliary knowledge sources \citep{gupta2025llms}.

Compared with existing LLM4BO methods, LIMBO provides a more structured form of knowledge injection by translating LLM-derived domain knowledge into explicit mechanism basis functions embedded in the probabilistic surrogate. It is related to prior- and knowledge-guided BO \citep{souza2021bayesian,hvarfner2024general,khatamsaz2023physics} and to semi-parametric GP or model-discrepancy modeling, where structured components are combined with a GP residual to capture unexplained variation \citep{wackernagel2003multivariate,kennedy2001bayesian}. Unlike fixed knowledge priors or model-discrepancy corrections, LIMBO uses LLM-generated mechanism hypotheses as posterior-calibrated surrogate components that can be evaluated, adjusted, and revised during optimization. LIMBO is also related to self-correcting Bayesian optimization \citep{hvarfner2023self}, which uses statistical distances between predictive distributions to guide GP hyperparameter learning during optimization. In contrast, LIMBO measures posterior discrepancies to calibrate and revise LLM-generated mechanism hypotheses, coupling optimization with interpretability.

\section{Problem Formulation and Background} 
\label{sec:problem_formulation}

In this section, we formulate the sequential black-box optimization problem and briefly review BO; the main notation is summarized in Supplementary Appendix A.

\textbf{Problem Formulation.}
We consider the sequential black-box optimization problem over the search space $\mathcal{X} \subset \mathbb{R}^d$. The objective is to find the global maximizer of the unknown, expensive-to-evaluate objective function $F: \mathcal{X} \to \mathbb{R}$:
$
    x^\star = \arg \max_{x \in \mathcal{X}} F(x).
$
In scientific discovery scenarios, such as chemical reaction optimization or hyperparameter tuning, we cannot access the analytical form of $F$ or its gradients. Instead, at each step $t$, the algorithm queries a point $x_t$ and obtains the black-box evaluation:
$
    y_t = F(x_t).
$
At step $t$, the optimization algorithm makes decisions based on the historical dataset $\mathcal{D}_{t-1} = \{(x_i, y_i)\}_{i=1}^{N_{t-1}}$. The primary goal is to find the best solution within a restricted total evaluation budget $T$.

\textbf{Bayesian Optimization (BO).}
BO optimizes an expensive black-box objective $F$ by fitting a probabilistic surrogate to observations
$\mathcal{D}_{t-1}=\{(x_i,y_i)\}_{i=1}^{N_{t-1}}$
and selecting
$x_t=\arg\max_{x\in\mathcal{X}}\alpha_t(x\mid\mathcal{D}_{t-1})$.
A Gaussian Process (GP) is commonly used to obtain the predictive posterior
$\mathcal{N}(\mu_{t-1}(x),\sigma_{t-1}^2(x))$.
The acquisition function balances exploitation and exploration; we adopt the Upper Confidence Bound (UCB),
$
    \alpha_t^{\mathrm{UCB}}(x)
    =\mu_{t-1}(x)+\sqrt{\beta_t}\sigma_{t-1}(x),
$
where $\beta_t>0$ controls exploration.
Other common choices include Probability of Improvement, Expected Improvement, and Knowledge Gradient \cite{frazier2018tutorial}.

\section{Methods}
\label{sec:methods}

We introduce {LIMBO}, which comprises three core components: LLM-guided mechanism feature generation, joint mechanism--residual modeling, and divergence-aware acquisition, as illustrated in \cref{fig:work_flow}.

\subsection{LLM-Guided Mechanism Functions}
\label{subsec:mechanism_features}
Standard BO typically treats inputs as numerical coordinates and does not directly exploit variable semantics, physical units, or domain-specific background knowledge unless they are manually encoded. LIMBO addresses this by prompting an LLM to act as a domain expert, taking task descriptions, variable names, physical units, domains, and observations $\mathcal{D}_t$ as prompts. By reasoning over this semantic context, the LLM explicitly formulates hypotheses about the underlying physical relationships. Rather than outputting direct numerical predictions, it generates a diverse set of symbolic mathematical expressions as mechanism features that encapsulate these domain insights. These expressions then serve as mechanistic basis functions, effectively translating prior background knowledge into a structured mathematical format to accelerate the optimization. Formally, this translation defines a set of mechanism-inspired basis functions at each iteration $t$ that map each raw input $x\in\mathcal{X}$ to a structured representation:
\begin{equation}
    \phi(\mathbf{x}) = [\phi_1(\mathbf{x}), \phi_2(\mathbf{x}), \ldots, \phi_{P_t}(\mathbf{x})]^\top \in \mathbb{R}^{P_t}.
\end{equation}



For instance, the generated features may encode concentration interactions in chemistry or capacity--regularization effects in HPO, reducing the burden of learning complex nonlinear trends from sparse observations and improving surrogate accuracy in high-performing regions under limited evaluation budgets.



LLM-generated mechanism-inspired basis functions may be numerically unstable or poorly scaled. To screen and standardize these functions before surrogate fitting, LIMBO constructs an input-only reference set
$X_{\mathrm{ref}}=\{\mathbf{x}_j\}_{j=1}^{N_{\mathrm{ref}}}$
by Latin hypercube sampling (LHS) over $\mathcal{X}$. Each generated expression is evaluated on $X_{\mathrm{ref}}$; expressions that produce non-finite values or other numerical instabilities are rejected, and the LLM is prompted to regenerate them.  $X_{\mathrm{ref}}$ contains only input locations and requires no additional evaluations.


Simultaneously, to guarantee that all features are mapped to a uniform scale and share a comparable order of magnitude, we compute their empirical mean $m_p$ and standard deviation $s_p$ over $X_{\text{ref}}$ for standardization:
\begin{equation}
\begin{aligned}
    m_p &= \frac{1}{N_{\text{ref}}} \sum_{j=1}^{N_{\text{ref}}} \phi_p(\mathbf{x}_{j}), \\
    s_p &= \sqrt{\frac{1}{N_{\text{ref}} - 1} \sum_{j=1}^{N_{\text{ref}}} \left(\phi_p(\mathbf{x}_{j}) - m_p\right)^2}.
\end{aligned}
\end{equation}
Features with non-finite values or near-zero empirical variance on $X_{\mathrm{ref}}$ are regenerated. The standardized mechanism features are then defined as:
\begin{equation}
\begin{aligned}
    \tilde{\phi}_p(\mathbf{x}) &= \frac{\phi_p(\mathbf{x}) - m_p}{s_p}, \\
    \tilde{\phi}(\mathbf{x}) &= [\tilde{\phi}_1(\mathbf{x}), \ldots, \tilde{\phi}_{P_t}(\mathbf{x})]^\top.
\end{aligned}
\end{equation}

This standardization ensures consistent numerical ranges. To further prevent ill-conditioning during surrogate modeling, we strictly bound the feature count $P_t$ (typically $d$ to $2d$) and automatically filter out highly collinear features on $X_{\text{ref}}$. Supplementary Appendix D details the complete prompting, validation, and repair protocols.

\subsection{Joint Mechanism-Residual Modeling}
\label{subsec:joint_modeling}
Given the standardized mechanistic functions $\tilde{\phi}(\mathbf{x})$, LIMBO uses $f$ to denote the surrogate latent function and defines it as a semi-parametric Gaussian process that jointly models the mechanism-induced trend and the remaining unexplained component:
\begin{equation}
    f(\mathbf{x})
    =
    \mu_0
    +
    \tilde{\phi}(\mathbf{x})^\top\theta
    +
    h(\mathbf{x}),
    \label{eq:joint_model}
\end{equation}
where $\mu_0$ is a constant bias, $\theta$ denotes the coefficients of the mechanistic basis functions, and $h(\mathbf{x})$ is a residual function modeled by a Gaussian process. The prior is specified as
\begin{equation}
    \theta\sim \mathcal{N}(0,I_{P_t}),
    h(\cdot)\sim \mathcal{GP}(0,k_\psi(\cdot,\cdot)),
    \label{eq:joint_prior}
\end{equation}
with mutually independent $\theta$ and $h$. This prior does not regard the LLM-generated mechanism as a hard constraint or a fixed prior mean. Instead, the mechanism is introduced into the model as explicit basis functions whose contributions are learned from data.\par

Given the available data before iteration $t$,
\begin{equation}
    \mathcal{D}_t
    =
    \{(\mathbf{x}_i,y_i)\}_{i=1}^{N_{t}},
\end{equation}
let $N=N_{t}$ and define
\begin{equation}
    X=(\mathbf{x}_1,\ldots,\mathbf{x}_N)^\top,
    \mathbf{y}=(y_1,\ldots,y_N)^\top.
\end{equation}
The standardized feature matrix is
\begin{equation}
    \tilde{\Phi}
    =
    \left[
    \tilde{\phi}(\mathbf{x}_1),
    \ldots,
    \tilde{\phi}(\mathbf{x}_N)
    \right]^\top
    \in \mathbb{R}^{N\times {P_t}}.
\end{equation}

Since both $\theta$ and $h_X$ are Gaussian and the model is linear in them, the latent function values are jointly Gaussian:
\begin{equation}
    \mathbf{f}_X
    =
    \mu_0\mathbf{1}_N
    +
    \tilde{\Phi}\theta
    +
    h_X,
\end{equation}
and hence
\begin{equation}
    \mathbf{f}_X\mid X
    \sim
    \mathcal{N}
    \left(
    \mu_0\mathbf{1}_N,
    K_f
    \right),
    K_f
    =
    \tilde{\Phi}\tilde{\Phi}^\top
    +
    K_\psi(X,X).
    \label{eq:joint_marginal}
\end{equation}
Equivalently, after marginalizing out $\theta$ and $h$, the surrogate itself follows a Gaussian process:
\begin{equation}
\begin{aligned}
    f(\mathbf{x})
    &\sim
    \mathcal{GP}
    \left(
    \mu_0,
    k_f(\mathbf{x},\mathbf{x}')
    \right),\\
    k_f(\mathbf{x},\mathbf{x}')
    &=
    \tilde{\phi}(\mathbf{x})^\top
    \tilde{\phi}(\mathbf{x}')
    +
    k_\psi(\mathbf{x},\mathbf{x}').
\end{aligned}
\label{eq:joint_kernel}
\end{equation}
Thus, LIMBO remains a standard GP model, but with a joint kernel combining a mechanistic linear kernel and a residual kernel.
For initialization, we first fit the mechanism component to the observations and then fit a GP to the resulting residuals.
Using this initialization, the bias $\mu_0$ and the residual kernel hyperparameters $\psi$ are jointly estimated by maximizing the marginal likelihood of the current data.

The posterior over the mechanism coefficients is
\begin{equation}
    \theta\mid\mathcal{D}_t
    \sim
    \mathcal{N}(m_\theta,S_\theta),
    \label{eq:theta_posterior}
\end{equation}
where
\begin{equation}
\begin{aligned}
    m_\theta
    &=
    \tilde{\Phi}^\top
    K_f^{-1}
    (\mathbf{y}-\mu_0\mathbf{1}_N),\\
    S_\theta
    &=
    I_{P_t}
    -
    \tilde{\Phi}^\top
    K_f^{-1}
    \tilde{\Phi}.
\end{aligned}
\label{eq:theta_posterior_params}
\end{equation}
Our two-stage initialization encourages the mechanism component to capture the dominant trends of the objective, while the residual GP models the remaining unexplained variations. The resulting posterior indicates how strongly the data support each mechanistic function. If a feature is not useful, its posterior coefficient can shrink toward zero or remain highly uncertain.

The mechanism-only posterior prediction at a candidate point $\mathbf{x}$ is
\begin{equation}
\begin{aligned}
    P_{\mathbf{x}}^{\mathrm{mech}}
    &=
    \mu_0+\tilde{\phi}(\mathbf{x})^\top\theta
    \mid\mathcal{D}_t \\
    &=
    \mathcal{N}
    \left(
    \mu_{\mathrm{mech}}(\mathbf{x}),
    \sigma_{\mathrm{mech}}^2(\mathbf{x})
    \right),
\end{aligned}
    \label{eq:mech_posterior}
\end{equation}
with
\begin{equation}
\begin{aligned}
    \mu_{\mathrm{mech}}(\mathbf{x})
    &=
    \mu_0
    +
    \tilde{\phi}(\mathbf{x})^\top m_\theta,\\
    \sigma_{\mathrm{mech}}^2(\mathbf{x})
    &=
    \tilde{\phi}(\mathbf{x})^\top
    S_\theta
    \tilde{\phi}(\mathbf{x}).
\end{aligned}
    \label{eq:mech_posterior_params}
\end{equation}

The full posterior prediction combines the mechanistic component and the residual GP:
\begin{equation}
    Q_{\mathbf{x}}
    =
    f(\mathbf{x})\mid\mathcal{D}_t
    =
    \mathcal{N}
    \left(
    \mu_f(\mathbf{x}),
    \sigma_f^2(\mathbf{x})
    \right),
    \label{eq:full_posterior}
\end{equation}
where
\begin{equation}
\begin{aligned}
    \mu_f(\mathbf{x})
    &=
    \mu_0
    +
    k_f(X,\mathbf{x})^\top
    K_f^{-1}
    (\mathbf{y}-\mu_0\mathbf{1}_N),\\
    \sigma_f^2(\mathbf{x})
    &=
    k_f(\mathbf{x},\mathbf{x})
    -
    k_f(X,\mathbf{x})^\top
    K_f^{-1}
    k_f(X,\mathbf{x}).
\end{aligned}
\label{eq:full_posterior_params}
\end{equation}
For clarity, we present the noise-free latent-function form; in practice, $K_f$ is replaced by $K_f+\sigma_n^2 I_N$, with $\sigma_n^2$ estimated by maximum marginal likelihood for numerical stability and noisy observation.
This joint posterior provides a built-in mechanism for correction behavior. The posterior over $\theta$ evaluates whether the data support the proposed mechanistic basis functions, while the residual GP $h(\mathbf{x})$ captures systematic deviations that those basis functions cannot explain. Therefore, even if the LLM-generated mechanism is partially inaccurate or incomplete, the model is not forced to follow it: unreliable mechanistic functions can be downweighted in the posterior, and the residual component can capture the unexplained structure. In this sense, LIMBO treats mechanism knowledge as a soft, testable hypothesis rather than a fixed constraint. Detailed mathematical derivations are provided in {Supplementary Appendix} B.

\subsection{Divergence-Aware Acquisition Function}
\label{subsec:acquisition_function}

The joint mechanism-residual posterior provides two views at any candidate point $\mathbf{x}$. The first is the full posterior
$Q_{\mathbf{x}}=\mathcal{N}(\mu_f(\mathbf{x}),\sigma_f^2(\mathbf{x}))$, which combines the mechanistic component and the residual GP. The second is the mechanism-only posterior
$P_{\mathbf{x}}^{\mathrm{mech}}=\mathcal{N}(\mu_{\mathrm{mech}}(\mathbf{x}),\sigma_{\mathrm{mech}}^2(\mathbf{x}))$, which reflects what the current mechanistic basis functions alone imply. LIMBO uses the discrepancy between these two distributions to identify regions where the proposed mechanism is likely inaccurate or incomplete.

Specifically, we take the data-calibrated full posterior $Q_{\mathbf{x}}$ as the reference and measure how well the mechanism-only posterior $P_{\mathbf{x}}^{\mathrm{mech}}$ approximates it:
\begin{equation}
    D_{\mathrm{KL},t}(\mathbf{x})
    =
    D_{\mathrm{KL}}
    \left(
    Q_{\mathbf{x}}
    \,\Vert\,
    P_{\mathbf{x}}^{\mathrm{mech}}
    \right).
    \label{eq:kl_discrepancy_def}
\end{equation}
A large value indicates that the mechanism-only posterior inadequately explains the full prediction. For Gaussian posteriors, it has the closed form:

\begin{equation}
\begin{aligned}
    D_{\mathrm{KL},t}(\mathbf{x})
    &=
    \log
    \frac{
    {\sigma}_{\mathrm{mech}}(\mathbf{x})
    }{
    {\sigma}_{f}(\mathbf{x})
    } \\
     & + 
    \frac{
    {\sigma}_{f}^{2}(\mathbf{x})
    +
    \left(
    \mu_f(\mathbf{x})
    -
    \mu_{\mathrm{mech}}(\mathbf{x})
    \right)^2
    }{
    2{\sigma}_{\mathrm{mech}}^{2}(\mathbf{x})
    }
    -
    \frac{1}{2},
\end{aligned}
\label{eq:kl_discrepancy}
\end{equation}

A large $D_{\mathrm{KL},t}(\mathbf{x})$ indicates that the mechanism-only prediction $P_{\mathbf{x}}^{\mathrm{mech}}$ and the full posterior prediction $Q_{\mathbf{x}}$ give inconsistent explanations at $\mathbf{x}$. In other words, the current mechanistic basis functions predict one behavior, while the joint model, after accounting for the residual GP, predicts another. Such points are especially informative because the true evaluation value obtained at $\mathbf{x}$ can reveal which explanation is closer to the underlying system. 

After querying a high-discrepancy point, the new observation is added to $\mathcal{D}_{t+1}$ and fed back to the LLM together with the previous mechanism features and their posterior diagnostics---specifically, the posterior moments of the coefficients ($m_\theta, S_\theta$), residual errors, and high-KL locations. These diagnostics condition subsequent LLM revisions on posterior evidence rather than on the task description alone. The LLM can then revise the mechanistic function by adjusting or replacing hypotheses that conflict with the data, and the joint model is subsequently re-fitted with the updated basis. Consequently, mechanism learning in LIMBO operates as an iterative correction process: high-discrepancy sampling exposes where the current mechanism fails, empirical observations provide evidence for correction, and subsequent iterations continuously refine the mechanism so that its predictions gradually align with both the full posterior and the observed system. Supplementary Appendix G traces this process through iteration-level HPO and chemistry case studies.

LIMBO selects the next evaluation point by augmenting UCB with the mechanism-discrepancy score:
\begin{equation}
\begin{aligned}
    \alpha_t(\mathbf{x})
    &=
    \mu_f(\mathbf{x})
    + \sqrt{\beta_t}\sigma_f(\mathbf{x})
    + \lambda_t D_{\mathrm{KL},t}(\mathbf{x}),\\
    \lambda_t
    &=
    \frac{\lambda_0}{t},
    \qquad \lambda_0\ge0.
\end{aligned}
\label{eq:kl_ucb}
\end{equation}
The first two terms constitute GP-UCB, while the third directs sampling toward regions where the mechanism-only and full posteriors disagree. Here, \(D_{\mathrm{KL},t}(\mathbf{x})\) is computed before the query at iteration \(t\).


For Gaussian posteriors, $D_{\mathrm{KL},t}(\mathbf{x})$ has a closed-form expression. When the mechanism's features are differentiable almost everywhere, the acquisition function can be optimized using gradient-based methods, which are more efficient than traditional heuristic algorithms.

The decaying coefficient $\lambda_t$ controls how strongly LIMBO emphasizes the correction of mechanism hypotheses during optimization. In the early stage, when the LLM-generated mechanism has not yet been sufficiently calibrated, the KL reward encourages the algorithm to query regions that can test and revise inaccurate mechanism hypotheses. In the later stage, as $\lambda_t$ gradually decreases, the acquisition function places greater emphasis on optimizing the objective, avoiding excessive budget allocation to regions with large mechanism discrepancy but low objective values. This schedule also makes LIMBO focus more on mechanistic information in promising regions: as optimization proceeds, $\mathcal{D}_t$ accumulates more high-quality observations, which are fed back to the LLM and the joint posterior. Therefore, the mechanism-calibration process increasingly focuses on explaining high-value regions, which are often more important in practical optimization tasks than accurately modeling mechanisms in low-value regions. We also discuss the no-regret property of the proposed acquisition function in Supplementary Appendix C. \cref{alg:limbo} outlines the complete workflow of our proposed framework.

\begin{algorithm}[t!]
   \caption{The LIMBO Framework}
   \label{alg:limbo}
   \begin{algorithmic}
      \STATE {\bfseries Input:} Objective function $F$, search space $\mathcal{X}$, task description $S_{des}$, initial data $\mathcal{D}_{0}$, reference set $X_{\mathrm{ref}}$, iterations $T$, $\beta_t$, $\lambda_0$.
      \STATE {\bfseries Output:} Best found solution $\mathbf{x}^*$ and mechanistic functions.

      \STATE Generate initial mechanistic functions $\phi(\mathbf{x})$ using the LLM with $S_{des}$ and $\mathcal{D}_{0}$.

      \FOR{$t=1$ {\bfseries to} $T$}
         \STATE Numerically screen and standardize $\phi(\mathbf{x})$ on $X_{\mathrm{ref}}$ to obtain $\tilde{\phi}(\mathbf{x})$.
         \STATE Fit the joint mechanism-residual GP in \cref{eq:joint_model} using $\mathcal{D}_{t-1}$.
         \STATE Compute the acquisition function $\alpha_t(\mathbf{x})$ in \cref{eq:kl_ucb}.
         \STATE Select $\mathbf{x}_{new}=\arg\max_{\mathbf{x}\in\mathcal{X}}\alpha_t(\mathbf{x})$.
         \STATE Evaluate $y_{new}=F(\mathbf{x}_{new})$ and update $\mathcal{D}_{t}\leftarrow\mathcal{D}_{t-1}\cup\{(\mathbf{x}_{new},y_{new})\}$.
         \STATE Feed $\mathcal{D}_{t}$ and posterior diagnostics back to the LLM to revise the mechanism functions $\phi(\mathbf{x})$.
      \ENDFOR

      \STATE {\bfseries Return:} Best found solution $\mathbf{x}^*$ in $\mathcal{D}_{T}$ and the final mechanistic functions.
   \end{algorithmic}
\end{algorithm}

\section{Experiments}
\label{sec:experiments}

We evaluate LIMBO on synthetic, HPO, and chemistry benchmarks, considering optimization efficiency, surrogate quality in high-performing regions, ablations, key hyperparameter sensitivity, and computational cost.

\subsection{Experimental Setup}
\label{subsec:experiments_setup}

\textbf{Benchmarks.}
We evaluate our framework on a diverse suite of benchmarks ranging from synthetic functions to real-world problems, including HPO and chemistry benchmarks, all formulated as maximization problems.\par

\textit{Synthetic Benchmarks.}
We first consider standard synthetic test functions implemented through BoTorch \citep{balandat2020botorch}, including Ackley-6D, Hartmann-3D, Schwefel-6D, Rosenbrock-2D, Levy-2D, and Griewank-2D. These tasks are primarily used as \textbf{robustness} tests. Unlike realistic tasks, they do not provide meaningful task background or domain semantics. The LLM is given only the search space and the current dataset, so the generated mechanism features can be generic or partially irrelevant. This setting tests whether LIMBO can avoid being misled by unreliable mechanisms and maintain optimization performance.\par

\textit{Real-world Problems.}
For HPO problems, we use benchmarks from YAHPO Gym \citep{pfisterer2022yahpo}. The selected tasks cover Support Vector Machine (SVM), Random Forest (ranger), Decision Tree (rpart), and regularized generalized linear model (glmnet) configurations with various optimization objectives, such as accuracy and F1 score. These tasks provide meaningful hyperparameter semantics for LLMs, including regularization strength, dropout rates, tree-related parameters, and sampling ratios. For chemistry benchmarks, we use selected continuous and reaction-optimization tasks from Olympus \citep{hase2021olympus}, including alkoxylation, photobleaching, and continuous-flow SnAr benchmarks. These tasks contain variables and background information with clear scientific meanings, such as temperature and residence time. We use these real-world benchmarks to evaluate whether LIMBO improves both \textbf{optimization efficiency} and the surrogate model's \textbf{generalization}.

\textbf{Baselines.}
We compare LIMBO with both non-LLM and LLM-assisted BO baselines. For non-LLM methods, we use BoTorch to implement standard Bayesian optimization with GP and UCB acquisition function \citep{srinivas2009gaussian, balandat2020botorch}, and include the strong general-purpose black-box optimizer HEBO \citep{cowen2022hebo}. Furthermore, we introduce PFNs4BO \citep{muller2023pfns4bo}, which uses prior-data-fitted networks (PFNs) as an in-context surrogate model, thereby providing a recent foundation-model baseline that does not rely on task-specific LLM reasoning. However, due to its dimensionality constraint, PFNs4BO is only applicable to tasks with fewer than 18 dimensions. For LLM-assisted methods, we compare against CAKE \citep{suwandi2026adaptive}, LGBO \citep{yuanunleashing}, and LMABO \citep{ngo2026adaptive}. 
To ensure fairness and statistical reliability, all experiments are repeated five times with different random seeds. Across all runs, methods share identical search spaces, objectives, and evaluation budgets. For each seed, the initial observations are generated using Latin hypercube sampling (LHS) and are held fixed across all methods. The number of initial observations and subsequent optimization steps scales with task dimensionality: 6 and 10 for 2D, 8 and 12 for 3D, 10 and 20 for 4D, 15 and 25 for 6D, and 50 and 70 for 50D. All main experiments use \texttt{Qwen3-32B} with provider-default decoding settings, without task-specific tuning of LLM decoding hyperparameters. The detailed settings are provided in {Supplementary Appendix E}. \par

\begin{table*}[t]
\centering
{\small
\setlength{\tabcolsep}{1pt}
\begin{tabular}{@{}ll*{7}{c}@{}}
\toprule
Group & Task & GPBO & HEBO & PFNs4BO & CAKE & LGBO & LMABO & LIMBO \\
\midrule

\multirow{6}{*}{Syn.}
& Ackley
& $-8.66(2.75)$
& $-7.20(3.38)$
& $-13.75(2.49)$
& $-15.17(2.43)$
& $-13.53(1.87)$
& $-11.85(3.36)$
& $\mathbf{-6.11}(5.93)$ \\

& Hartmann
& $3.83(.01)$
& $3.82(.03)$
& $3.81(.05)$
& $3.83(.01)$
& $\mathbf{3.84}(.01)$
& $3.83(.03)$
& $3.82(.05)$ \\

& Schwefel
& $-1305(297)$
& $-1071(106)$
& $-1272(226)$
& $\mathbf{-1053}(156)$
& $-1542(29)$
& $-1328(71)$
& $-1187(62)$ \\

& Rosenbrock
& $-32.91(47.92)$
& $\mathbf{-9.53}(2.76)$
& $-20.81(29.21)$
& $-96.65(164.43)$
& $-10.34(14.29)$
& $-23.24(28.35)$
& $-21.71(28.81)$ \\

& Levy
& $-1.38(.19)$
& $-1.22(1.63)$
& $\mathbf{-1.12}(1.66)$
& $-1.98(1.32)$
& $-1.63(1.39)$
& $-1.24(.84)$
& $-1.55(1.72)$ \\

& Griewank
& $-.78(.57)$
& $-.77(.56)$
& $-.71(.36)$
& $-.49(.35)$
& $-.79(.36)$
& $-.66(.47)$
& $\mathbf{-.12}(.33)$ \\

\midrule

\multirow{10}{*}{HPO}
& glmnet/AUC
& $.9174(.0010)$
& $.6894(.1305)$
& $.9263(.0101)$
& $.9312(.0099)$
& $.6025(.1628)$
& $.9304(.0063)$
& $\mathbf{.9664}(.0042)$ \\

& glmnet/F1
& $.8678(.0721)$
& $.8671(.0713)$
& $.8321(.0879)$
& $.8321(.0880)$
& $.7234(.0013)$
& $.8879(.0015)$
& $\mathbf{.9055}(.0002)$ \\

& rpart/AUC
& $.8905(.0146)$
& $.8987(.0143)$
& $.9006(.0133)$
& $.9048(.0031)$
& $.8855(.0177)$
& $.8961(.0135)$
& $\mathbf{.9106}(.0036)$ \\

& rpart/F1
& $.8700(.0039)$
& $.8654(.0024)$
& $.8719(.0033)$
& $.8648(.0027)$
& $.8661(.0036)$
& $.8679(.0038)$
& $\mathbf{.8735}(.0016)$ \\

& ranger/Acc
& $.9495(.0022)$
& $.9510(.0010)$
& $.9492(.0024)$
& $.9494(.0026)$
& $.9504(.0012)$
& $.9482(.0029)$
& $\mathbf{.9525}(.0012)$ \\

& ranger/BAcc
& $.6721(.0041)$
& $.6582(.0027)$
& $.6673(.0169)$
& $.6749(.0057)$
& $.6253(.0045)$
& $.6751(.0035)$
& $\mathbf{.6858}(.0025)$ \\

& SVM/Acc
& $.9370(.0025)$
& $.9343(.0015)$
& $.9329(.0017)$
& $.9326(.0019)$
& $.9316(.0055)$
& $.9372(.0049)$
& $\mathbf{.9416}(.0022)$ \\

& SVM/BAcc
& $.9107(.0017)$
& $.7686(.0052)$
& $.8864(.0006)$
& $.8989(.0105)$
& $.8256(.1131)$
& $.8988(.0105)$
& $\mathbf{.9527}(.0074)$ \\

& super/Acc
& $.9770(.0044)$
& $.9760(.0023)$
& --
& $.9761(.0015)$
& $.9740(.0043)$
& $.9733(.0077)$
& $\mathbf{.9801}(.0052)$ \\

& super/BAcc
& $.9458(.0105)$
& $.9245(.0004)$
& --
& $.9264(.0019)$
& $.9206(.0013)$
& $.9467(.0267)$
& $\mathbf{.9607}(.0093)$ \\

\midrule

\multirow{4}{*}{Chem.}
& alkox
& $63.27(33.79)$
& $68.08(30.72)$
& $65.07(31.81)$
& $81.16(30.78)$
& $60.02(27.48)$
& $77.31(32.01)$
& $\mathbf{96.58}(9.07)$ \\

& snar
& $-.2440(.0171)$
& $-.2389(.0026)$
& $-.2343(.0045)$
& $\mathbf{-.2341}(.0038)$
& $-.2993(.0406)$
& $-.2451(.0138)$
& $-.2354(.0024)$ \\

& photo\_wf3
& $-.0911(.0004)$
& $-.0907(.0009)$
& $-.0900(.0009)$
& $-.0904(.0005)$
& $-.0952(.0050)$
& $-.0953(.0064)$
& $\mathbf{-.0860}(.0019)$ \\

& photo\_pce10
& $-.1136(.0094)$
& $-.1210(.0131)$
& $-.1243(.0158)$
& $-.1273(.0113)$
& $-.1280(.0182)$
& $-.1175(.0116)$
& $\mathbf{-.1095}(.0038)$ \\

\bottomrule
\end{tabular}
}
\caption{Optimization results.
Values are reported as mean (standard deviation); leading zeros are omitted.}
\label{tab:optimization_results}
\end{table*}

\subsection{Main Results on Optimization and Surrogate}
\label{subsec:main_results}
We present the main results from three perspectives: robustness on synthetic benchmarks, optimization on real-world benchmarks, and the quality of the learned surrogate in high-performing regions. Optimization curves for all benchmarks are provided in Supplementary Appendix F.

\textbf{Robustness on Synthetic Benchmarks.}
Table~\ref{tab:optimization_results} reports the results on synthetic benchmarks. These tasks lack a domain-specific background, so the LLM-generated mechanisms may be incorrect or irrelevant. This setting is therefore used to examine whether LIMBO remains robust when the mechanism prior is weak or misspecified. We report the mean and standard deviation over five random seeds. The results show that even in the absence of informative background knowledge, LIMBO achieves performance no worse than mainstream baselines, demonstrating its robustness to unreliable mechanism priors.

\textbf{Optimization on Real-world Benchmarks.}
Table~\ref{tab:optimization_results} reports the optimization results on HPO and chemistry benchmarks. Compared with synthetic functions, these tasks provide meaningful variable semantics and task background, allowing LIMBO to construct more informative mechanism features. The results show that on real-world problems with clear background information and meaningful parameter semantics, LIMBO finds better solutions within the same evaluation budget as competitive baselines.

\textbf{Surrogate Quality.}
Beyond final optimization performance, we further assess the quality of the learned surrogate in high-performing regions.  In Bayesian optimization, prediction accuracy is not equally important across the entire search space; what matters more is whether the surrogate correctly identifies and ranks promising candidates. Accurate ranking in high-performing regions is crucial because acquisition maximization relies on the surrogate to guide the search toward competitive solutions.

For each task and random seed, we sample $10^6$ held-out candidates from $\mathcal{X}$ and retain the top $0.1\%$ by true objective value as a high-value test subset. We then compute Spearman's rank correlation between surrogate predictions and true values on this subset. This rank-based metric is better aligned with model-based optimization than pointwise errors such as MSE, since optimization primarily requires identifying and ordering promising candidates rather than predicting their objective values with high accuracy~\citep{tan2025offline}. Table~\ref{tab:surrogate_generalization} shows that LIMBO consistently improves this correlation over the standard GP surrogate, indicating better surrogate quality in high-performing regions.


\begin{table}[t]
\centering

{\small
\setlength{\tabcolsep}{2pt}
\begin{tabular}{@{}lccc@{}}
\toprule
Task & GP w/o Mechanism & LIMBO  & Improvement \\
\midrule
glmnet/AUC   & 0.3143  & 0.7044 & \textbf{0.3901} \\
glmnet/F1    & 0.3384  & 0.6626 & \textbf{0.3242} \\
rpart/AUC    & -0.0951 & 0.3530 & \textbf{0.4481} \\
rpart/F1     & 0.0513  & 0.3167 & \textbf{0.2654} \\
ranger/Acc  & -0.0366 & 0.0850 & \textbf{0.1216} \\
ranger/BAcc & 0.1866  & 0.3128 & \textbf{0.1262} \\
SVM/Acc    & 0.2483  & 0.5715 & \textbf{0.3232} \\
SVM/BAcc   & 0.5302  & 0.6856 & \textbf{0.1554} \\
super/Acc   & 0.0767  & 0.1362 & \textbf{0.0595} \\
super/BAcc  & -0.0238 & 0.0635 & \textbf{0.0873} \\
\midrule
alkox        & 0.6099  & 0.6961 & \textbf{0.0862} \\
snar         & 0.2545  & 0.4342 & \textbf{0.1797} \\
photo\_wf3   & 0.2270  & 0.3605 & \textbf{0.1335} \\
photo\_pce10 & 0.0977  & 0.3306 & \textbf{0.2329} \\
\bottomrule
\end{tabular}
}
\caption{Spearman correlation on the top-$0.1\%$ high-value candidate subset. Higher is better.}
\label{tab:surrogate_generalization}
\end{table}

\subsection{Ablation and Further Experiments}
\label{subsec:additional_experiments}

\begin{table*}[t]
\centering
{\small
\setlength{\tabcolsep}{4pt}
\begin{tabular}{@{}llcccc@{}}
\toprule
Group & Task & Full LIMBO & w/o KL Guidance 
& Fixed Mechanism & Fixed Mechanism w/o KL \\
\midrule

\multirow{10}{*}{HPO}
& glmnet/AUC
& $\mathbf{0.9664}(0.0042)$
& $0.9641(0.0046)$
& $0.9626(0.0051)$
& $0.9630(0.0049)$ \\

& glmnet/F1
& $\mathbf{0.9055}(0.0002)$
& $0.9042(0.0007)$
& $0.9045(0.0010)$
& $0.9047(0.0009)$ \\

& rpart/AUC
& $\mathbf{0.9106}(0.0036)$
& $0.9083(0.0045)$
& $0.9059(0.0058)$
& $0.9067(0.0052)$ \\

& rpart/F1
& $\mathbf{0.8735}(0.0016)$
& $0.8722(0.0055)$
& $0.8719(0.0059)$
& $0.8723(0.0057)$ \\

& ranger/Acc
& $\mathbf{0.9525}(0.0012)$
& $0.9508(0.0016)$
& $0.9506(0.0018)$
& $0.9503(0.0015)$ \\

& ranger/BAcc
& $\mathbf{0.6858}(0.0025)$
& $0.6812(0.0058)$
& $0.6778(0.0084)$
& $0.6786(0.0079)$ \\

& SVM/Acc
& $\mathbf{0.9416}(0.0022)$
& $0.9368(0.0065)$
& $0.9327(0.0108)$
& $0.9339(0.0097)$ \\

& SVM/BAcc
& $\mathbf{0.9527}(0.0074)$
& $0.9497(0.0087)$
& $0.9451(0.0126)$
& $0.9462(0.0118)$ \\

& super/Acc
& $\mathbf{0.9801}(0.0052)$
& $0.9702(0.0025)$
& $0.9751(0.0092)$
& $0.9632(0.0118)$ \\

& super/BAcc
& $\mathbf{0.9607}(0.0093)$
& $0.9423(0.0120)$
& $0.9537(0.0082)$
& $0.9467(0.0092)$ \\

\midrule

\multirow{4}{*}{Chem.}
& alkox
& $\mathbf{96.5844}(9.0654)$
& $93.8065(11.8427)$
& $89.7342(16.9185)$
& $90.5128(15.8741)$ \\

& snar
& $\mathbf{-0.2354}(0.0024)$
& $-0.2362(0.0028)$
& $-0.2387(0.0054)$
& $-0.2381(0.0049)$ \\

& photo\_wf3
& $\mathbf{-0.0860}(0.0019)$
& $-0.0880(0.0028)$
& $-0.0896(0.0041)$
& $-0.0892(0.0039)$ \\

& photo\_pce10
& $\mathbf{-0.1095}(0.0038)$
& $-0.1115(0.0082)$
& $-0.1140(0.0106)$
& $-0.1134(0.0101)$ \\

\bottomrule
\end{tabular}
}
\caption{Ablation results of iterative mechanism revision and 
KL-guided sampling on real-world benchmarks. Results are reported 
as mean (standard deviation) over five random seeds. 
The best mean result for each task is highlighted in bold.}
\label{tab:main_ablation}
\end{table*}

\textbf{Ablation Study.}
To disentangle the benefits of iterative mechanism revision and KL-guided sampling from those of simply incorporating LLM-generated mechanism features, we compare four configurations under identical experimental settings:

\noindent (1) \textit{Full LIMBO.} 
Retains both iterative mechanism revision and KL guidance, serving as the reference for evaluating the complete optimization--interpretability feedback loop.

\noindent (2) \textit{w/o KL guidance.} 
Removes the KL discrepancy term while retaining iterative mechanism revision. This variant examines whether sampling points with large posterior discrepancies provides additional benefits beyond standard UCB.

\noindent (3) \textit{Fixed mechanism features.} 
Generates mechanism features only once at initialization and keeps them fixed, while retaining posterior coefficient learning and KL guidance. This variant examines whether iteratively revising mechanism hypotheses provides additional benefits beyond calibrating a fixed set of LLM-generated features.

\noindent (4) \textit{Fixed mechanism features w/o KL guidance.} 
Removes both iterative mechanism revision and KL guidance. This variant examines whether the performance gains of LIMBO arise merely from incorporating LLM-generated features or from the complete feedback loop.

As shown in Table~\ref{tab:main_ablation}, Full LIMBO achieves the best mean optimization results on all 14 real-world tasks.  These results support the benefits of both KL-guided sampling and iterative mechanism revision, highlighting the importance of coupling optimization with mechanism calibration. Further details on the ablation studies are provided in Supplementary Appendix H.

\textbf{Sensitivity Analysis.}
We analyze sensitivity to the initial KL weight $\lambda_0$ and LLM backbone. LIMBO is stable across moderate $\lambda_0$ values. Stronger LLMs generate more reliable executable mechanism functions; 8B-scale models often require repeated code correction, making them less practical despite lower cost. Detailed results are provided in Supplementary Appendix I. 

\textbf{Mechanism Evolution Analysis.} Beyond objective maximization, LIMBO ultimately outputs posterior-validated mechanistic expressions that provide human-interpretable insights for domain scientists. As detailed in Supplementary Appendix G, iteration-level HPO and chemistry case studies show how posterior evidence progressively retains supported mechanism hypotheses and revises weak ones.

\textbf{Computational Efficiency.}
We further analyze the computational overhead of LIMBO, including surrogate fitting and acquisition optimization. Detailed results are provided in Supplementary Appendix J.



\section{Conclusion} 

In this paper, we propose LIMBO, an LLM-guided Interpretable Mechanism-Calibrated Bayesian Optimization framework that injects LLM-derived domain knowledge into BO via explicit mechanistic basis functions. Through mechanism-residual GP modeling and KL-guided posterior-discrepancy sampling, LIMBO treats LLM-generated mechanisms as soft, posterior-calibrated hypotheses rather than fixed priors or hard constraints. Experiments on synthetic, HPO, and chemistry benchmarks show that LIMBO improves optimization efficiency and surrogate quality in high-performing regions while remaining robust to unreliable LLM-generated mechanisms.

\bibliography{refs}

\clearpage
\onecolumn
\appendix
\begin{center}
    {\LARGE\bfseries Technical Appendix\par}
\end{center}
\vspace{1em}

\section{Notation Table}
\label{app:notation}
In this section, we summarize the key notations used throughout the paper in \cref{tab:notation}.
\begin{center}
\renewcommand{\arraystretch}{1.2}
\begin{longtable}{p{0.22\textwidth} p{0.70\textwidth}}
\caption{Main notation used in LIMBO.}
\label{tab:notation} \\
\toprule
\textbf{Notation} & \textbf{Description} \\
\midrule
\endfirsthead

\caption[]{Main notation used in LIMBO (continued).} \\
\toprule
\textbf{Notation} & \textbf{Description} \\
\midrule
\endhead

\midrule
\multicolumn{2}{r}{\textit{Continued on next page}} \\
\endfoot

\bottomrule
\endlastfoot

\multicolumn{2}{l}{\textit{\textbf{1. Problem Formulation \& Data}}} \\
$\mathcal{X}$ & Search space of the black-box optimization problem, with $\mathcal{X}\subset\mathbb{R}^d$. \\
$d$ & Input dimension of the search space. \\
$\mathbf{x}$  & Candidate input point in $\mathcal{X}$. \\
$F$ & True unknown expensive black-box function. \\
$f$ & Surrogate model for $F$. \\
$\mathcal{D}_t$ & Dataset collected up to iteration $t$, $\mathcal{D}_t =\{(\mathbf{x_t},y_t)\}_{t=1}^{N_t}$. \\
$N_t$ & Number of observations in $\mathcal{D}_t$. \\
$T$ & Total evaluation budget. \\
$X_{\mathrm{ref}}$ & Reference point set used to validate and standardize. \\

\midrule
\multicolumn{2}{l}{\textit{\textbf{2. Mechanism-Residual Surrogate}}} \\
$\phi_p$ & The $p$-th LLM-generated mechanistic basis function. \\
$P_t$ & Number of mechanistic basis functions at iteration $t$. \\
$\tilde{\phi}_p$ & Standardized $p$-th mechanistic basis function. \\
$\mu_0$ & The value of the bias term. \\
$\theta$ & Coefficients of the mechanistic basis functions. \\
$m_\theta, S_\theta$ & Posterior mean and covariance of $\theta$. \\
$h(\mathbf{x})$ & Residual function modeled by a Gaussian process. \\
$P_{\mathbf{x}}^{\mathrm{mech}}$ & Mechanism-only posterior prediction at $\mathbf{x}$. \\
$\mu_{\mathrm{mech}}(\mathbf{x})$ & Mean of the mechanism-only posterior. \\
$\sigma_{\mathrm{mech}}^2(\mathbf{x})$ & Variance of the mechanism-only posterior. \\
$Q_{\mathbf{x}}$ & Full posterior prediction at $\mathbf{x}$, combining the mechanism component and residual GP. \\
$\mu_f(\mathbf{x})$ & Mean of the full posterior. \\
$\sigma_f^2(\mathbf{x})$ & Variance of the full posterior. \\

\midrule
\multicolumn{2}{l}{\textit{\textbf{3. Acquisition Function}}} \\
$\alpha_t(\mathbf{x})$ & Acquisition function used to select the next evaluation point at iteration $t$. \\
$\beta_t$ & Exploration parameter in the UCB term. \\
$D_{\mathrm{KL},t}(\mathbf{x})$ & KL-based mechanism discrepancy score between the full posterior and mechanism-only posterior. \\
$\lambda_0$ & Initial scale of the KL discrepancy weight. \\

\end{longtable}
\end{center}

\section{Mathematical Derivations for Joint Mechanism-Residual Modeling}
\label{app:mathematical_derivations}

This section provides the derivations for the joint mechanism-residual surrogate. Throughout this section, posterior quantities are conditioned on the fitted kernel hyperparameters and use an empirical-Bayes plug-in estimate $\hat{\mu}_0$ for the constant bias. Therefore, uncertainty in $\mu_0$ is not included in the reported posterior variances.

For compactness, define
\begin{equation}
    \tilde{K}
    =
    K_f+\sigma_n^2 I_N,
    \qquad
    K_f=\tilde{\Phi}\tilde{\Phi}^\top+K_\psi(X,X).
    \label{eq:app_tilde_K}
\end{equation}
For consistency with the main text, the latent-function formulas can be recovered by setting $\sigma_n^2=0$, so that $\tilde{K}=K_f$. In practice, we use $\tilde{K}=K_f+\sigma_n^2 I_N$, where $\sigma_n^2$ is estimated by maximum marginal likelihood to account for noisy observations and improve numerical stability; a small jitter is further added when needed.

\subsection{Marginal Distribution and Joint Kernel}

Recall the LIMBO surrogate:
\begin{equation}
    f(\mathbf{x})
    =
    \mu_0
    +
    \tilde{\phi}(\mathbf{x})^\top\theta
    +
    h(\mathbf{x}),
\end{equation}
where
\begin{equation}
    \theta\sim\mathcal{N}(0,I_P),
    \qquad
    h(\cdot)\sim\mathcal{GP}(0,k_\psi(\cdot,\cdot)),
\end{equation}
and $\theta$ and $h$ are independent. For observed inputs
$X=(\mathbf{x}_1,\ldots,\mathbf{x}_N)^\top$, let
\begin{equation}
\begin{aligned}
    h_X
    &=
    [h(\mathbf{x}_1),\ldots,h(\mathbf{x}_N)]^\top,\\
    \tilde{\Phi}
    &=
    [\tilde{\phi}(\mathbf{x}_1),\ldots,\tilde{\phi}(\mathbf{x}_N)]^\top .
\end{aligned}
\end{equation}
With Gaussian observation noise, the observation vector satisfies
\begin{equation}
    \mathbf{y}
    =
    \mu_0\mathbf{1}_N
    +
    \tilde{\Phi}\theta
    +
    h_X
    +
    \epsilon,
    \qquad
    \epsilon\sim\mathcal{N}(0,\sigma_n^2I_N).
    \label{eq:app_obs_model}
\end{equation}
Since $\theta$, $h_X$, and $\epsilon$ are mutually independent,
\begin{equation}
    \mathbb{E}[\mathbf{y}]
    =
    \mu_0\mathbf{1}_N,
\end{equation}
and
\begin{equation}
\begin{aligned}
    \mathrm{Cov}(\mathbf{y})
    &=
    \mathrm{Cov}(\tilde{\Phi}\theta)
    +
    \mathrm{Cov}(h_X)
    +
    \mathrm{Cov}(\epsilon) \\
    &=
    \tilde{\Phi}I_P\tilde{\Phi}^\top
    +
    K_\psi(X,X)
    +
    \sigma_n^2 I_N \\
    &=
    \tilde{\Phi}\tilde{\Phi}^\top
    +
    K_\psi(X,X)
    +
    \sigma_n^2 I_N
    =
    \tilde{K}.
\end{aligned}
\label{eq:app_y_cov}
\end{equation}
Thus,
\begin{equation}
    \mathbf{y}\mid X,\mu_0,\psi,\sigma_n^2
    \sim
    \mathcal{N}
    \left(
    \mu_0\mathbf{1}_N,
    \tilde{K}
    \right).
    \label{eq:app_marginal_y}
\end{equation}

After marginalizing over $\theta$ and $h$, the latent surrogate is itself a Gaussian process:
\begin{equation}
    f(\cdot)
    \sim
    \mathcal{GP}
    \left(
    \mu_0,
    k_f(\cdot,\cdot)
    \right),
\end{equation}
where
\begin{equation}
    k_f(\mathbf{x},\mathbf{x}')
    =
    \tilde{\phi}(\mathbf{x})^\top
    \tilde{\phi}(\mathbf{x}')
    +
    k_\psi(\mathbf{x},\mathbf{x}').
    \label{eq:app_joint_kernel}
\end{equation}

\subsection{Marginal Likelihood and Bias Estimation}

The negative log marginal likelihood of the observed data is
\begin{equation}
\begin{aligned}
    \mathcal{L}(\mu_0,\psi,\sigma_n^2)
    &=
    \frac{1}{2}
    (\mathbf{y}-\mu_0\mathbf{1}_N)^\top
    \tilde{K}^{-1}
    (\mathbf{y}-\mu_0\mathbf{1}_N) \\
    &\quad
    +
    \frac{1}{2}\log|\tilde{K}|
    +
    \frac{N}{2}\log(2\pi).
\end{aligned}
\label{eq:app_nlml}
\end{equation}
For fixed $\psi$ and $\sigma_n^2$, differentiating \cref{eq:app_nlml} with respect to $\mu_0$ and setting the derivative to zero gives
\begin{equation}
\begin{aligned}
    \frac{\partial \mathcal{L}}{\partial \mu_0}
    &=
    -
    \mathbf{1}_N^\top
    \tilde{K}^{-1}
    (\mathbf{y}-\mu_0\mathbf{1}_N)
    =
    0.
\end{aligned}
\end{equation}
Therefore,
\begin{equation}
    \hat{\mu}_0
    =
    \left(
    \mathbf{1}_N^\top
    \tilde{K}^{-1}
    \mathbf{1}_N
    \right)^{-1}
    \mathbf{1}_N^\top
    \tilde{K}^{-1}
    \mathbf{y}.
    \label{eq:app_mu0_hat}
\end{equation}

\subsection{Full Posterior Prediction}

For a candidate point $\mathbf{x}$, define
\begin{equation}
    k_f(X,\mathbf{x})
    =
    k_\psi(X,\mathbf{x})
    +
    \tilde{\Phi}\tilde{\phi}(\mathbf{x}),
\end{equation}
where $k_\psi(X,\mathbf{x})=[k_\psi(\mathbf{x}_1,\mathbf{x}),\ldots,k_\psi(\mathbf{x}_N,\mathbf{x})]^\top$.
The joint distribution of $\mathbf{y}$ and $f(\mathbf{x})$ is
\begin{equation}
    \begin{bmatrix}
        \mathbf{y}\\
        f(\mathbf{x})
    \end{bmatrix}
    \sim
    \mathcal{N}
    \left(
    \begin{bmatrix}
        \mu_0\mathbf{1}_N\\
        \mu_0
    \end{bmatrix},
    \begin{bmatrix}
        \tilde{K} & k_f(X,\mathbf{x})\\
        k_f(X,\mathbf{x})^\top & k_f(\mathbf{x},\mathbf{x})
    \end{bmatrix}
    \right).
    \label{eq:app_joint_y_fx}
\end{equation}
Applying the Gaussian conditioning formula gives
\begin{equation}
    Q_{\mathbf{x}}
    :=
    \mathrm{Law}\left(f(\mathbf{x})\mid\mathcal{D}_t\right)
    =
    \mathcal{N}
    \left(
    \mu_f(\mathbf{x}),
    \sigma_f^2(\mathbf{x})
    \right),
\end{equation}
where
\begin{equation}
\begin{aligned}
    \mu_f(\mathbf{x})
    &=
    \hat{\mu}_0
    +
    k_f(X,\mathbf{x})^\top
    \tilde{K}^{-1}
    (\mathbf{y}-\hat{\mu}_0\mathbf{1}_N),\\
    \sigma_f^2(\mathbf{x})
    &=
    k_f(\mathbf{x},\mathbf{x})
    -
    k_f(X,\mathbf{x})^\top
    \tilde{K}^{-1}
    k_f(X,\mathbf{x}).
\end{aligned}
\label{eq:app_full_posterior_params}
\end{equation}

\subsection{Posterior over Mechanism Coefficients}

From \cref{eq:app_obs_model},
\begin{equation}
    \mathrm{Cov}(\theta,\mathbf{y})
    =
    \mathbb{E}
    \left[
    \theta
    (\mathbf{y}-\mu_0\mathbf{1}_N)^\top
    \right].
\end{equation}
Since $\mathbf{y}-\mu_0\mathbf{1}_N=\tilde{\Phi}\theta+h_X+\epsilon$, and $\theta$ is independent of $h_X$ and $\epsilon$,
\begin{equation}
\begin{aligned}
    \mathrm{Cov}(\theta,\mathbf{y})
    &=
    \mathbb{E}
    \left[
    \theta
    (\tilde{\Phi}\theta+h_X+\epsilon)^\top
    \right] \\
    &=
    \mathbb{E}[\theta\theta^\top]\tilde{\Phi}^\top
    =
    \tilde{\Phi}^\top.
\end{aligned}
\label{eq:app_cov_theta_y}
\end{equation}
Therefore,
\begin{equation}
    \begin{bmatrix}
        \theta\\
        \mathbf{y}
    \end{bmatrix}
    \sim
    \mathcal{N}
    \left(
    \begin{bmatrix}
        0\\
        \mu_0\mathbf{1}_N
    \end{bmatrix},
    \begin{bmatrix}
        I_{P} & \tilde{\Phi}^\top\\
        \tilde{\Phi} & \tilde{K}
    \end{bmatrix}
    \right).
    \label{eq:app_joint_theta_y}
\end{equation}
Again, applying the Gaussian conditioning formula yields
\begin{equation}
    \theta\mid\mathcal{D}_t
    \sim
    \mathcal{N}(m_\theta,S_\theta),
\end{equation}
with
\begin{equation}
\begin{aligned}
    m_\theta
    &=
    \tilde{\Phi}^\top
    \tilde{K}^{-1}
    (\mathbf{y}-\hat{\mu}_0\mathbf{1}_N),\\
    S_\theta
    &=
    I_P
    -
    \tilde{\Phi}^\top
    \tilde{K}^{-1}
    \tilde{\Phi}.
\end{aligned}
\label{eq:app_theta_posterior_params}
\end{equation}

\subsection{Mechanism-only Posterior}

We define the mechanism-only predictive law as the marginal posterior distribution of the mechanism component obtained by setting the residual correction to zero:
\begin{equation}
    P_{\mathbf{x}}^{\mathrm{mech}}
    :=
    \left(
    \hat{\mu}_0+\tilde{\phi}(\mathbf{x})^\top\theta
    \right)\mid\mathcal{D}_t
    =
    \mathcal{N}
    \left(
    \mu_{\mathrm{mech}}(\mathbf{x}),
    \sigma_{\mathrm{mech}}^2(\mathbf{x})
    \right),
\end{equation}
where
\begin{equation}
\begin{aligned}
    \mu_{\mathrm{mech}}(\mathbf{x})
    &=
    \hat{\mu}_0
    +
    \tilde{\phi}(\mathbf{x})^\top m_\theta,\\
    \sigma_{\mathrm{mech}}^2(\mathbf{x})
    &=
    \tilde{\phi}(\mathbf{x})^\top
    S_\theta
    \tilde{\phi}(\mathbf{x}).
\end{aligned}
\label{eq:app_mech_posterior_params}
\end{equation}

\subsection{KL Discrepancy between the Two Posteriors}

Finally, let
\begin{equation}
\begin{aligned}
    Q_{\mathbf{x}}
    &=
    \mathcal{N}
    \left(
    \mu_f(\mathbf{x}),
    \sigma_f^2(\mathbf{x})
    \right),\\
    P_{\mathbf{x}}^{\mathrm{mech}}
    &=
    \mathcal{N}
    \left(
    \mu_{\mathrm{mech}}(\mathbf{x}),
    \sigma_{\mathrm{mech}}^2(\mathbf{x})
    \right).
\end{aligned}
\end{equation}
We assume $\sigma_f^2(\mathbf{x})>0$ and $\sigma_{\mathrm{mech}}^2(\mathbf{x})>0$; in implementation, both variances are lower bounded by a small jitter constant. For one-dimensional Gaussian distributions
$q=\mathcal{N}(\mu_q,\sigma_q^2)$ and
$p=\mathcal{N}(\mu_p,\sigma_p^2)$,
\begin{equation}
    D_{\mathrm{KL}}(q\Vert p)
    =
    \log\frac{\sigma_p}{\sigma_q}
    +
    \frac{
    \sigma_q^2+(\mu_q-\mu_p)^2
    }{
    2\sigma_p^2
    }
    -
    \frac{1}{2}.
\end{equation}
Substituting $q=Q_{\mathbf{x}}$ and $p=P_{\mathbf{x}}^{\mathrm{mech}}$ gives
\begin{equation}
\begin{aligned}
    D_{\mathrm{KL},t}(\mathbf{x})
    &=
    D_{\mathrm{KL}}
    \left(
    Q_{\mathbf{x}}
    \Vert
    P_{\mathbf{x}}^{\mathrm{mech}}
    \right) \\
    &=
    \log
    \frac{
    \sigma_{\mathrm{mech}}(\mathbf{x})
    }{
    \sigma_f(\mathbf{x})
    }
    +
    \frac{
    \sigma_f^2(\mathbf{x})
    +
    \left(
    \mu_f(\mathbf{x})
    -
    \mu_{\mathrm{mech}}(\mathbf{x})
    \right)^2
    }{
    2\sigma_{\mathrm{mech}}^2(\mathbf{x})
    }
    -
    \frac{1}{2}.
\end{aligned}
\label{eq:app_kl_closed_form}
\end{equation}
Thus, the KL term increases when the full posterior and the mechanism-only posterior disagree in either mean or uncertainty. This provides a quantitative signal for identifying regions where the LLM-generated mechanisms are insufficient and where additional observations can most directly correct the mechanistic hypotheses.

\section{No-Regret Preservation Discussion}
\label{app:regret_bounds}

This section discusses the regret behavior of LIMBO. Our goal is not to claim an unconditional no-regret guarantee for LIMBO under arbitrary LLM revisions. Arbitrary changes to the LLM-generated feature map can change the induced joint kernel and invalidate a fixed-kernel GP-UCB analysis. Instead, we provide a conditional preservation result: if the KL posterior-discrepancy term is bounded and the predictive drift induced by mechanism revisions is controlled, then the decaying KL bonus preserves GP-UCB-style no-regret behavior up to an additional drift term.

Our discussion builds on the standard GP-UCB regret analysis \citep{srinivas2009gaussian,srinivas2012information}. We do not reestablish the GP-UCB confidence event or the information-gain variance bound. Instead, we isolate the effect of two additions in LIMBO: the bounded KL-based posterior-discrepancy bonus and the possible drift caused by revising the LLM-generated mechanism feature map.

At iteration $t$, let $\mu_{f,t-1}(\mathbf{x})$ and $\sigma_{f,t-1}(\mathbf{x})$ denote the full mechanism-residual posterior mean and standard deviation computed from $\mathcal{D}_{t-1}$. Define the UCB component
\begin{equation}
    U_t(\mathbf{x})
    =
    \mu_{f,t-1}(\mathbf{x})
    +
    \sqrt{\beta_t}\sigma_{f,t-1}(\mathbf{x}).
    \label{eq:app_ucb_component}
\end{equation}
The LIMBO acquisition is
\begin{equation}
    \alpha_t(\mathbf{x})
    =
    U_t(\mathbf{x})
    +
    \lambda_t D_{\mathrm{KL},t-1}(\mathbf{x}),
    \qquad
    \lambda_t=\frac{\lambda_0}{t}.
    \label{eq:app_limbo_kl_ucb}
\end{equation}
Here $D_{\mathrm{KL},t-1}(\mathbf{x})$ denotes the KL discrepancy between the full mechanism-residual posterior and the mechanism-only posterior computed before selecting the $t$-th query point.

For Gaussian posteriors, the KL discrepancy is finite whenever both predictive variances are strictly positive. In practical implementations, the search space is bounded, generated features are standardized, kernels are bounded on compact domains, and GP posteriors include observation noise, jitter, or variance floors. These numerical stabilizers prevent the mechanism-only posterior variance from degenerating. We assume that the KL discrepancy is uniformly bounded:
\begin{equation}
    0
    \le
    D_{\mathrm{KL},t-1}(\mathbf{x})
    \le
    D_{\max}
    <
    \infty,
    \qquad
    \forall \mathbf{x}\in\mathcal{X},\ \forall t\ge 1.
    \label{eq:app_kl_bound}
\end{equation}
A sufficient condition for \cref{eq:app_kl_bound} is that both predictive standard deviations are lower and upper bounded,
\begin{equation}
    0<\sigma_{\min}
    \le
    \sigma_f(\mathbf{x}),\sigma_{\mathrm{mech}}(\mathbf{x})
    \le
    \sigma_{\max}<\infty,
    \qquad
    \forall \mathbf{x}\in\mathcal{X},
\end{equation}
and the posterior mean difference is bounded,
\begin{equation}
    \left|
    \mu_f(\mathbf{x})-\mu_{\mathrm{mech}}(\mathbf{x})
    \right|
    \le
    M_\mu,
    \qquad
    \forall \mathbf{x}\in\mathcal{X}.
\end{equation}
Under these conditions, the Gaussian KL term satisfies
\begin{equation}
    D_{\mathrm{KL},t-1}(\mathbf{x})
    \le
    \log\frac{\sigma_{\max}}{\sigma_{\min}}
    +
    \frac{\sigma_{\max}^2+M_\mu^2}{2\sigma_{\min}^2}
    -
    \frac{1}{2}
    =:D_{\max}.
\end{equation}
Therefore, the KL bonus satisfies
\begin{equation}
    0
    \le
    \lambda_tD_{\mathrm{KL},t-1}(\mathbf{x})
    \le
    \frac{\lambda_0D_{\max}}{t}.
    \label{eq:app_bonus_bound}
\end{equation}

\begin{assumption}[Controlled confidence under mechanism drift]
\label{assump:controlled_drift}
There exists a nonnegative sequence $\{\epsilon_t\}_{t\ge 1}$ such that, with probability at least $1-\delta$, for all $t\ge 1$ and all $\mathbf{x}\in\mathcal{X}$,
\begin{equation}
    \left|
    F(\mathbf{x})
    -
    \mu_{f,t-1}(\mathbf{x})
    \right|
    \le
    \sqrt{\beta_t}
    \sigma_{f,t-1}(\mathbf{x})
    +
    \epsilon_t.
    \label{eq:controlled_confidence}
\end{equation}
Moreover, the cumulative drift is sublinear:
\begin{equation}
    \sum_{t=1}^{T}\epsilon_t=o(T).
    \label{eq:sublinear_drift}
\end{equation}
\end{assumption}

Assumption~\ref{assump:controlled_drift} relaxes the standard GP-UCB confidence event by allowing an additional confidence slack $\epsilon_t$. This slack captures the extra predictive drift introduced by revising the LLM-generated mechanism feature map or by updating surrogate hyperparameters. When the feature map and kernel hyperparameters are fixed, and the standard GP-UCB confidence event holds, one can take $\epsilon_t=0$.

\begin{assumption}[Variance-sum bound]
\label{assump:variance_sum}
For the sequence of full mechanism-residual posteriors used by LIMBO, there exists $C_\sigma>0$ and a nondecreasing sequence $\Gamma_T$ such that
\begin{equation}
    \sum_{t=1}^{T}
    \sigma_{f,t-1}^2(\mathbf{x}_t)
    \le
    C_\sigma \Gamma_T.
    \label{eq:variance_sum_bound}
\end{equation}
\end{assumption}

For a fixed validated mechanism feature map, $\Gamma_T$ can be taken as the usual maximum information gain $\gamma_T$ associated with the fixed joint kernel
\begin{equation}
    k_f(\mathbf{x},\mathbf{x}')
    =
    \tilde{\phi}(\mathbf{x})^\top
    \tilde{\phi}(\mathbf{x}')
    +
    k_\psi(\mathbf{x},\mathbf{x}').
\end{equation}
For adaptive mechanism revisions, Assumption~\ref{assump:variance_sum} abstracts the requirement that the cumulative posterior variance along the selected points remains controlled.

\begin{theorem}[No-regret preservation under bounded KL discrepancy and controlled mechanism drift]
\label{thm:app_limbo_regret_drift}
Let $\mathbf{x}^{\star}\in\arg\max_{\mathbf{x}\in\mathcal{X}}F(\mathbf{x})$, and define
\begin{equation}
    r_t
    =
    F(\mathbf{x}^{\star})-F(\mathbf{x}_t),
    \qquad
    R_T
    =
    \sum_{t=1}^{T}r_t.
\end{equation}
Suppose Assumptions~\ref{assump:controlled_drift} and~\ref{assump:variance_sum} hold, $\beta_t$ is nondecreasing, $\mathbf{x}_t$ maximizes \cref{eq:app_limbo_kl_ucb}, and the KL discrepancy satisfies \cref{eq:app_kl_bound}. Then, with probability at least $1-\delta$,
\begin{equation}
    R_T
    \le
    2\sqrt{C_\sigma T\beta_T\Gamma_T}
    +
    \lambda_0D_{\max}H_T
    +
    2\sum_{t=1}^{T}\epsilon_t,
    \label{eq:app_limbo_regret_bound_drift}
\end{equation}
where $H_T=\sum_{t=1}^{T}1/t$ is the $T$-th harmonic number. Since $H_T\le 1+\log T$,
\begin{equation}
    R_T
    =
    \mathcal{O}
    \left(
    \sqrt{T\beta_T\Gamma_T}
    +
    \lambda_0D_{\max}\log T
    +
    \sum_{t=1}^{T}\epsilon_t
    \right).
\end{equation}
Consequently, if
\begin{equation}
    \beta_T\Gamma_T=o(T),
    \qquad
    \sum_{t=1}^{T}\epsilon_t=o(T),
\end{equation}
then
\begin{equation}
    \frac{R_T}{T}\to 0.
\end{equation}
\end{theorem}

\begin{proof}
Let
\begin{equation}
    U_t(\mathbf{x})
    =
    \mu_{f,t-1}(\mathbf{x})
    +
    \sqrt{\beta_t}\sigma_{f,t-1}(\mathbf{x}).
\end{equation}
On the controlled confidence event in Assumption~\ref{assump:controlled_drift}, for any $\mathbf{x}\in\mathcal{X}$,
\begin{equation}
    F(\mathbf{x})
    \le
    U_t(\mathbf{x})+\epsilon_t,
    \label{eq:upper_conf_with_drift}
\end{equation}
and
\begin{equation}
\begin{aligned}
    F(\mathbf{x})
    &\ge
    \mu_{f,t-1}(\mathbf{x})
    -
    \sqrt{\beta_t}\sigma_{f,t-1}(\mathbf{x})
    -
    \epsilon_t \\
    &=
    U_t(\mathbf{x})
    -
    2\sqrt{\beta_t}\sigma_{f,t-1}(\mathbf{x})
    -
    \epsilon_t.
\end{aligned}
\label{eq:lower_conf_with_drift}
\end{equation}
Applying \cref{eq:upper_conf_with_drift} to $\mathbf{x}^{\star}$ and \cref{eq:lower_conf_with_drift} to $\mathbf{x}_t$, we obtain
\begin{equation}
\begin{aligned}
    r_t
    &=
    F(\mathbf{x}^{\star})-F(\mathbf{x}_t) \\
    &\le
    U_t(\mathbf{x}^{\star})
    -
    U_t(\mathbf{x}_t)
    +
    2\sqrt{\beta_t}\sigma_{f,t-1}(\mathbf{x}_t)
    +
    2\epsilon_t.
\end{aligned}
\label{eq:regret_decomp_drift}
\end{equation}

Since $\mathbf{x}_t$ maximizes
$U_t(\mathbf{x})+\lambda_tD_{\mathrm{KL},t-1}(\mathbf{x})$, we have
\begin{equation}
    U_t(\mathbf{x}_t)
    +
    \lambda_tD_{\mathrm{KL},t-1}(\mathbf{x}_t)
    \ge
    U_t(\mathbf{x}^{\star})
    +
    \lambda_tD_{\mathrm{KL},t-1}(\mathbf{x}^{\star}).
\end{equation}
Rearranging gives
\begin{equation}
\begin{aligned}
    U_t(\mathbf{x}^{\star})-U_t(\mathbf{x}_t)
    &\le
    \lambda_t
    \left[
    D_{\mathrm{KL},t-1}(\mathbf{x}_t)
    -
    D_{\mathrm{KL},t-1}(\mathbf{x}^{\star})
    \right] \\
    &\le
    \lambda_tD_{\max},
\end{aligned}
\label{eq:ucb_difference_bound_drift}
\end{equation}
where the last inequality uses the non-negativity of KL divergence and the uniform bound in \cref{eq:app_kl_bound}. Combining \cref{eq:regret_decomp_drift} and \cref{eq:ucb_difference_bound_drift} yields
\begin{equation}
    r_t
    \le
    2\sqrt{\beta_t}\sigma_{f,t-1}(\mathbf{x}_t)
    +
    \lambda_tD_{\max}
    +
    2\epsilon_t.
    \label{eq:instant_regret_drift}
\end{equation}

Summing over $t=1,\ldots,T$ gives
\begin{equation}
\begin{aligned}
    R_T
    &\le
    2
    \sum_{t=1}^{T}
    \sqrt{\beta_t}\sigma_{f,t-1}(\mathbf{x}_t)
    +
    D_{\max}
    \sum_{t=1}^{T}\lambda_t
    +
    2\sum_{t=1}^{T}\epsilon_t.
\end{aligned}
\label{eq:sum_regret_drift}
\end{equation}
Since $\beta_t$ is nondecreasing,
\begin{equation}
    \sum_{t=1}^{T}
    \sqrt{\beta_t}\sigma_{f,t-1}(\mathbf{x}_t)
    \le
    \sqrt{\beta_T}
    \sum_{t=1}^{T}
    \sigma_{f,t-1}(\mathbf{x}_t).
\end{equation}
By Cauchy--Schwarz and Assumption~\ref{assump:variance_sum},
\begin{equation}
\begin{aligned}
    \sum_{t=1}^{T}
    \sigma_{f,t-1}(\mathbf{x}_t)
    &\le
    \sqrt{
    T
    \sum_{t=1}^{T}
    \sigma_{f,t-1}^2(\mathbf{x}_t)
    } \\
    &\le
    \sqrt{C_\sigma T\Gamma_T}.
\end{aligned}
\end{equation}
Therefore,
\begin{equation}
    2
    \sum_{t=1}^{T}
    \sqrt{\beta_t}\sigma_{f,t-1}(\mathbf{x}_t)
    \le
    2\sqrt{C_\sigma T\beta_T\Gamma_T}.
\end{equation}
Moreover, since $\lambda_t=\lambda_0/t$,
\begin{equation}
    D_{\max}
    \sum_{t=1}^{T}\lambda_t
    =
    \lambda_0D_{\max}H_T.
\end{equation}
Substituting these bounds into \cref{eq:sum_regret_drift} proves \cref{eq:app_limbo_regret_bound_drift}. Finally, if $\beta_T\Gamma_T=o(T)$ and $\sum_{t=1}^{T}\epsilon_t=o(T)$, then
\begin{equation}
\begin{aligned}
    \frac{R_T}{T}
    &\le
    2\sqrt{
    \frac{C_\sigma\beta_T\Gamma_T}{T}
    }
    +
    \frac{\lambda_0D_{\max}H_T}{T}
    +
    \frac{2\sum_{t=1}^{T}\epsilon_t}{T}
    \to 0,
\end{aligned}
\end{equation}
because $H_T=\mathcal{O}(\log T)=o(T)$. This proves the result.
\end{proof}

\textbf{Interpretation of the drift term.}
The sequence $\epsilon_t$ should be interpreted as an additional confidence slack, rather than a direct distance between two feature maps. It captures the effects of time-varying surrogate components, including revisions to LLM-based mechanisms and empirical Bayes hyperparameter updates. One way to interpret this term is through comparison with a reference posterior. Suppose there exists a reference posterior $(\bar{\mu}_{t-1},\bar{\sigma}_{t-1})$ satisfying the standard GP-UCB confidence event,
\begin{equation}
    \left|
    F(\mathbf{x})
    -
    \bar{\mu}_{t-1}(\mathbf{x})
    \right|
    \le
    \sqrt{\beta_t}\bar{\sigma}_{t-1}(\mathbf{x}),
    \qquad
    \forall \mathbf{x}\in\mathcal{X}.
\end{equation}
If the LIMBO posterior satisfies
\begin{equation}
\begin{aligned}
    &
    \sup_{\mathbf{x}\in\mathcal{X}}
    \left|
    \mu_{f,t-1}(\mathbf{x})
    -
    \bar{\mu}_{t-1}(\mathbf{x})
    \right| \\
    &\quad+
    \sqrt{\beta_t}
    \sup_{\mathbf{x}\in\mathcal{X}}
    \left|
    \sigma_{f,t-1}(\mathbf{x})
    -
    \bar{\sigma}_{t-1}(\mathbf{x})
    \right|
    \le
    \epsilon_t,
\end{aligned}
\end{equation}
then Assumption~\ref{assump:controlled_drift} holds. In practice, small, consecutive changes in the posterior mean and variance provide empirical evidence that the drift term is small. However, the theorem only requires the controlled confidence condition stated above.

The controlled-drift condition is not unique to LIMBO. In practical Bayesian optimization, kernel hyperparameters are often re-estimated after each new observation by maximizing the marginal likelihood. Such empirical-Bayes updates also induce a time-varying posterior and are not covered by the simplest fixed-kernel GP-UCB analysis without additional assumptions. Conversely, fixed hyperparameters do not by themselves guarantee no-regret: if the resulting confidence event or variance-sum bound fails, the standard GP-UCB guarantee may not apply. Assumption~\ref{assump:controlled_drift} therefore treats LLM-based feature revisions and ordinary hyperparameter re-estimation in a unified way. Both are allowed as long as their induced predictive drift is kept under control.

\paragraph{Discussion.}
Theorem~\ref{thm:app_limbo_regret_drift} should be interpreted as a preservation result. The KL-based posterior-discrepancy bonus does not by itself guarantee better regret than GP-UCB. Rather, when the discrepancy is bounded and its weight decays harmonically, it contributes only a logarithmic term to cumulative regret. The additional term $2\sum_{t=1}^{T}\epsilon_t$ quantifies the cost of adaptive mechanism revision and hyperparameter learning.

The controlled-drift assumption does not require the LLM-generated mechanism functions to become exactly fixed. It only requires that their effect on the full posterior predictive surface becomes increasingly stable. This is reasonable in LIMBO because, as optimization proceeds, more observations accumulate in high-performing regions, posterior coefficient diagnostics become more informative, and later LLM revisions tend to refine supported mechanism families rather than replace the entire feature representation. Numerical screening, standardization, bounded feature count, and collinearity filtering further restrict arbitrarily high-magnitude changes in the induced surrogate. This stability requirement is also analogous to standard practical BO with empirical-Bayes hyperparameter learning. Kernel hyperparameters are often re-estimated after each new observation, which also induces a time-varying posterior not directly covered by the simplest fixed-kernel GP-UCB analysis. Therefore, the relevant condition is not that the surrogate representation never changes, but that the induced predictive drift remains controlled. Under such sublinear drift, LIMBO preserves no-regret behavior.

\section{Prompting Protocol and Mechanism Feature Generation}
\label{app:prompting}

This section provides the prompting protocol used in the LLM-Guided mechanism functions. The purpose of the LLM in LIMBO is not to directly optimize the black-box objective or propose the next query point. Instead, the LLM is used only to generate executable mechanistic basis functions $\phi(\mathbf{x})$, which are then validated, standardized, and incorporated into the mechanism-residual GP. This protocol makes the LLM-derived knowledge explicit, numerically testable, and correctable by posterior diagnostics.

At each optimization round, LIMBO constructs a structured prompt containing the task description, variable semantics, input ranges, historical observations, current best observations, and, after the first round, diagnostics from the previous mechanism-residual surrogate. The prompt contains one of the following stages:

\begin{itemize}
    \item \textbf{Initialization prompt.} Used before the first BO update. The LLM receives the task description, variable meanings, search ranges, and initial observations, and generates the first set of mechanistic functions.
    \item \textbf{Iteration prompt.} Used after each new observation. The LLM additionally receives the previous feature bundle, posterior coefficient diagnostics, prediction residuals, and KL discrepancy values. It is required to revise the mechanism features rather than generate candidate points.
    \item \textbf{Code output specification.} Appended to all feature-generation prompts. It defines the required executable Python interface. Outputs that do not follow this interface are rejected before model fitting.
    \item \textbf{Repair prompt.} Used when the generated feature code fails local validation. The validation errors and numerical diagnostics are fed back to the LLM, which must regenerate a complete corrected feature bundle.
\end{itemize}

\textbf{Initialization Prompt} is used to obtain the first feature bundle from the task context and the initial design.
\begin{promptbox}
\small
Design mechanistic functions for the following task.

\textcolor{taskorange}{\texttt{<Task Card>}}

Task: \placeholder{taskorange}{task\_description}

Objective: \placeholder{taskorange}{objective\_name}

Objective direction: \placeholder{taskorange}{maximize\_or\_minimize}

Variables:

\placeholder{taskorange}{variable\_table\_with\_name\_unit\_range\_and\_meaning}

\medskip

\textcolor{datayellow}{\texttt{<Data Card>}}

Initial observations:

\placeholder{datayellow}{initial\_dataset}

\medskip

\textcolor{instgreen}{Instructions}

Please first summarize the task context and the semantics of the variables. Use the initial observations only to calibrate numerical scales and check whether the proposed features are well-behaved. Then design \placeholder{instgreen}{d} to \placeholder{instgreen}{2d} mechanistic functions.

The features should encode plausible interactions, ratios, log-transforms, saturation effects, threshold effects, or other smooth domain-relevant relationships. They should not memorize the initial observations or encode point-specific rules.

Before finalizing, check the features at representative points: low-range, mid-range, high-range, and boundary points. Remove any feature that may produce NaN, Inf, unstable division, extreme magnitude, or illegal \texttt{log}/\texttt{sqrt} values.

Return the result in the required format.
\end{promptbox}

\textbf{Iteration Prompt} is used to revise the previous feature bundle after a new black-box evaluation is added to $\mathcal{D}_t$. The diagnostics are computed from the mechanism-residual surrogate and the KL discrepancy.
\begin{promptbox}
\small
Revise the mechanistic functions for the following optimization task.

\textcolor{taskorange}{\texttt{<Task Card>}}

Task: \placeholder{taskorange}{task\_description}

Objective: \placeholder{taskorange}{objective\_name}

Objective direction: \placeholder{taskorange}{maximize\_or\_minimize}

Variables:

\placeholder{taskorange}{variable\_table\_with\_name\_unit\_range\_and\_meaning}

\medskip

\textcolor{datayellow}{\texttt{<History Card>}}

Historical observations:

\placeholder{datayellow}{full\_observation\_history}

Current best observations:

\placeholder{datayellow}{current\_best\_observations}

Previous mechanistic functions:

\placeholder{datayellow}{previous\_feature\_bundle}

\medskip

\textcolor{diagblue}{\texttt{<Diagnostic Card>}}

Posterior coefficient diagnostics:

\placeholder{diagblue}{posterior\_coefficient\_diagnostics}

Mechanism-only predictions:

\placeholder{diagblue}{mechanism\_only\_predictions}

Full posterior predictions:

\placeholder{diagblue}{full\_posterior\_predictions}

Prediction residuals:

\placeholder{diagblue}{prediction\_residuals}

KL discrepancy values:

\placeholder{diagblue}{kl\_discrepancy\_values}

\medskip

\textcolor{instgreen}{Instructions}

Revise the mechanistic functions using the observation history and model diagnostics. Prefer local edits when existing features are numerically stable and supported by the posterior diagnostics. Remove unstable, redundant, or weakly supported features.

If some regions show a large KL discrepancy between the mechanism-only posterior and the full posterior, revise the feature bundle to better represent possible missing interactions or nonlinear effects in those regions.

Do not propose the next query point. Do not encode observed sample indices, objective values, current best points, or point-specific lookup rules. Return the revised feature bundle in the required format.
\end{promptbox}

\textbf{Code Output Specification} is appended to all feature-generation prompts. It constrains the LLM's output to executable feature code, preventing free-form, non-executable responses.
\begin{promptbox}
\small
\textcolor{instgreen}{\texttt{<Code Output Requirements>}}

Return exactly one Python code block.

The code must define a function named \texttt{compute\_mechanism\_features(X)}.

The input \texttt{X} is a two-dimensional NumPy array with shape \texttt{(n, d)} and contains input points in the original search-space scale.

The returned value \texttt{Phi} must be a two-dimensional NumPy array with shape \texttt{(n, p)}, where \texttt{p} is the number of generated mechanistic functions.

The implementation must satisfy the following requirements:

\begin{itemize}
    \item Use only \texttt{numpy} operations.
    \item Do not use file I/O, network access, random sampling, external packages, global state, or calls to the objective function.
    \item The function must be deterministic: the same input \texttt{X} must always return the same feature matrix \texttt{Phi}.
    \item The function must be vectorized over the first dimension of \texttt{X}.
    \item The code must define only smooth or piecewise-smooth feature transformations of the input variables that are differentiable almost everywhere.
    \item The code must not use objective values, observation indices, current best points, or hard-coded training examples.
    \item Protect all divisions with a small positive constant, such as \texttt{eps = 1e-6}.
    \item Ensure that all \texttt{log} and \texttt{sqrt} arguments are valid.
    \item Avoid operations that may cause overflow, underflow, NaN, Inf, or extreme feature magnitudes on valid points in the search space.
    \item The returned feature matrix must contain only finite real values.
    \item Do not standardize the features inside this function. Feature standardization is performed externally by LIMBO using the reference set.
\end{itemize}

Return no additional explanation outside the Python code block.
\end{promptbox}

Before entering the surrogate model, each generated feature bundle is validated locally without additional objective evaluations. LIMBO evaluates the generated feature functions on a reference set $X_{\mathrm{ref}}$ and boundary probe points. A feature bundle is rejected if any of the following conditions occur:

\begin{itemize}
    \item The code cannot be compiled or executed.
    \item The required function \texttt{compute\_mechanism\_features(X)} is missing.
    \item The returned feature matrix has an invalid shape.
    \item Any feature produces NaN or Inf values.
    \item Any feature has near-zero variance on $X_{\mathrm{ref}}$.
    \item Any feature has an extremely large magnitude.
    \item Duplicate or nearly collinear features are detected.
\end{itemize}

If validation fails, the failed checks and diagnostic details are inserted into the repair prompt. This process is repeated up to a maximum number of attempts. In later BO rounds, if regeneration fails repeatedly, LIMBO reuses the most recently validated feature bundle as a fallback.

\textbf{Repair Prompt} is used when the generated feature code fails local validation. It sends the validation feedback to the LLM and asks it to regenerate the complete feature bundle.
\begin{promptbox}
\small
The previous mechanistic function code failed validation.

\textcolor{diagblue}{\texttt{<Validation Card>}}

Failed checks:

\placeholder{diagblue}{failed\_checks}

Validation diagnostics:

\placeholder{diagblue}{validation\_diagnostics}

Error messages:

\placeholder{diagblue}{error\_messages}

\medskip

\textcolor{instgreen}{Instructions}

Regenerate the complete mechanistic function code. The new code must fix all failed checks and satisfy the required Python interface.

Ensure that the function returns a finite two-dimensional feature matrix for all valid inputs in the search space. Use stable denominators, valid \texttt{log}/\texttt{sqrt} arguments, and numerically safe transformations.

Do not return partial patches. Do not explain the error in prose. Return exactly one corrected Python code block in the required format.
\end{promptbox}

After validation, the accepted raw feature matrix is standardized on $X_{\mathrm{ref}}$. The resulting standardized feature vector $\tilde{\phi}(\mathbf{x})$ is then used in the joint mechanism-residual GP. Since $X_{\mathrm{ref}}$ is sampled only from the input domain, this validation and standardization procedure does not consume any expensive black-box evaluations.

\section{Experimental Setup Details}
\label{app:experimental_setup}
This section provides additional implementation details for the experimental protocol, including computing infrastructure and software versions, benchmark definitions, objective transformations, normalization, surrogate settings, acquisition optimization, and LLM configuration.

\subsection{Computing Infrastructure and Software Versions}
\label{subapp:computing_infrastructure}

All experiments were conducted on the same computational environment unless
otherwise specified. The hardware and software configuration is summarized in
\cref{tab:computing_infrastructure}. Although the machine contains multiple GPUs,
each experiment used only a single GPU.

\begin{table}[h]
\centering
\caption{Computing infrastructure and software versions used in the experiments.}
\label{tab:computing_infrastructure}
\small
\renewcommand{\arraystretch}{1.08}
\begin{tabular}{ll}
\toprule
Component & Specification \\
\midrule
GPU & Single GPU, 24 GB \\
System memory & 377 GiB \\
Python & 3.10.18 \\
PyTorch & 2.8.0+cu126 \\
BoTorch & 0.15.1 \\
GPyTorch & 1.14 \\
NumPy / SciPy & 1.26.4 / 1.15.3 \\
YAHPO Gym & 1.0.2 \\
Olympus & \texttt{olymp} 0.0.1b0 \\
HEBO & 0.3.6 \\
PFNs4BO & 0.1.5 \\
\bottomrule
\end{tabular}
\end{table}

\subsection{Synthetic Benchmark Functions}
\label{subapp:synthetic_benchmarks}

We use synthetic benchmark functions to evaluate whether LIMBO remains robust when the task has weak or uninformative semantic context. All tasks are formulated as maximization problems. For benchmark functions conventionally defined as minimization problems, we optimize the negated objective
\begin{equation}
    F(\mathbf{x})=-f_{\min}(\mathbf{x}).
\end{equation}
Thus, larger values are better. The global maximum value is $0$ for the negated Ackley, Schwefel, Rosenbrock, Levy, and Griewank functions. For Hartmann functions, we use the positive maximization form directly.

\begin{table}[h]
\centering
\caption{Synthetic benchmark functions used in our experiments. All tasks are treated as maximization problems.}
\label{tab:synthetic_benchmark_summary}
\footnotesize
\renewcommand{\arraystretch}{1.08}
\begin{tabular}{lclc}
\toprule
Task & Dim. & Search space & Global max. \\
\midrule
Ackley       & 6 & $[-32.768,32.768]^6$        & $0$ \\
Hartmann-3D  & 3 & $[0,1]^3$                    & $\approx 3.86278$ \\
Schwefel     & 6 & $[-500,500]^6$               & $\approx 0$ \\
Rosenbrock   & 2 & $[-5,10]^2$                  & $0$ \\
Levy         & 2 & $[-10,10]^2$                 & $0$ \\
Griewank     & 2 & $[-600,600]^2$               & $0$ \\
\bottomrule
\end{tabular}
\end{table}

\begin{enumerate}[leftmargin=*, label=\textbf{\arabic*.}]

\item \textbf{Ackley Function ($d=6$).}
The standard Ackley function is minimized at the origin. We use its negated form:
\begin{equation}
\begin{aligned}
F(\mathbf{x})
=
-\Bigg[
&-20\exp\left(
-0.2\sqrt{\frac{1}{d}\sum_{i=1}^{d}x_i^2}
\right)
-\exp\left(
\frac{1}{d}\sum_{i=1}^{d}\cos(2\pi x_i)
\right)
+20+e
\Bigg].
\end{aligned}
\end{equation}
The search space is $\mathbf{x}\in[-32.768,32.768]^6$. The global maximizer is $\mathbf{x}^\star=\mathbf{0}$ with $F(\mathbf{x}^\star)=0$.

\item \textbf{Hartmann 3-Dimensional Function ($d=3$).}
We use the maximization form:
\begin{equation}
F(\mathbf{x})
=
\sum_{i=1}^{4}
\alpha_i
\exp\left(
-\sum_{j=1}^{3}
A_{ij}(x_j-P_{ij})^2
\right),
\end{equation}
where $\mathbf{x}\in[0,1]^3$ and
\begin{equation}
\begin{aligned}
\boldsymbol{\alpha}
&=(1.0,1.2,3.0,3.2)^\top,\\
A
&=
\begin{pmatrix}
3.0 & 10 & 30 \\
0.1 & 10 & 35 \\
3.0 & 10 & 30 \\
0.1 & 10 & 35
\end{pmatrix},\\
P
&=
10^{-4}
\begin{pmatrix}
3689 & 1170 & 2673 \\
4699 & 4387 & 7470 \\
1091 & 8732 & 5547 \\
381  & 5743 & 8828
\end{pmatrix}.
\end{aligned}
\end{equation}
The global maximizer is approximately $(0.114614,0.555649,0.852547)$ with $F(\mathbf{x}^\star)\approx3.86278$.



\item \textbf{Schwefel Function ($d=6$).}
We use the negated Schwefel objective:
\begin{equation}
F(\mathbf{x})
=
-\left[
418.982887d
-
\sum_{i=1}^{d}
x_i\sin\left(\sqrt{|x_i|}\right)
\right].
\end{equation}
The search space is $\mathbf{x}\in[-500,500]^6$. The global maximizer is approximately $(420.9687,\ldots,420.9687)$ with $F(\mathbf{x}^\star)\approx0$.

\item \textbf{Rosenbrock Function ($d=2$).}
We use the negated Rosenbrock objective:
\begin{equation}
F(\mathbf{x})
=
-\sum_{i=1}^{d-1}
\left[
100(x_{i+1}-x_i^2)^2
+(x_i-1)^2
\right].
\end{equation}
The search space is $\mathbf{x}\in[-5,10]^2$. The global maximizer is $\mathbf{x}^\star=(1,1)$ with $F(\mathbf{x}^\star)=0$.

\item \textbf{Levy Function ($d=2$).}
Let
\begin{equation}
w_i=1+\frac{x_i-1}{4}.
\end{equation}
We use the negated Levy objective:
\begin{equation}
\begin{aligned}
F(\mathbf{x})
=
-\Bigg[
&\sin^2(\pi w_1)
+
\sum_{i=1}^{d-1}
(w_i-1)^2
\left(
1+10\sin^2(\pi w_i+1)
\right)\\
&+
(w_d-1)^2
\left(
1+\sin^2(2\pi w_d)
\right)
\Bigg].
\end{aligned}
\end{equation}
The search space is $\mathbf{x}\in[-10,10]^2$. The global maximizer is $\mathbf{x}^\star=(1,1)$ with $F(\mathbf{x}^\star)=0$.

\item \textbf{Griewank Function ($d=2$).}
We use the negated Griewank objective:
\begin{equation}
F(\mathbf{x})
=
-\left[
1
+
\frac{1}{4000}
\sum_{i=1}^{d}x_i^2
-
\prod_{i=1}^{d}
\cos\left(\frac{x_i}{\sqrt{i}}\right)
\right].
\end{equation}
The search space is $\mathbf{x}\in[-600,600]^2$. The global maximizer is $\mathbf{x}^\star=\mathbf{0}$ with $F(\mathbf{x}^\star)=0$.

\end{enumerate}

\subsection{LIMBO Hyperparameter Configuration}
\label{subapp:limbo_hyperparameters}

\begin{center}
\footnotesize
\renewcommand{\arraystretch}{1.12}
\begin{longtable}{p{0.30\textwidth} p{0.62\textwidth}}
\caption{Hyperparameter configuration for LIMBO.}
\label{tab:limbo_hyperparameters} \\
\toprule
\textbf{Parameter} & \textbf{Value / Configuration} \\
\midrule
\endfirsthead

\caption[]{Hyperparameter configuration for LIMBO (continued).} \\
\toprule
\textbf{Parameter} & \textbf{Value / Configuration} \\
\midrule
\endhead

\midrule
\multicolumn{2}{r}{\textit{Continued on next page}} \\
\endfoot

\bottomrule
\endlastfoot

\multicolumn{2}{l}{\textit{\textbf{1. Mechanism-Residual Surrogate}}} \\
Surrogate form
& Bayesian linear mechanism component plus a residual GP. \\
Residual kernel
& Mat\'ern-$5/2$ kernel with ARD lengthscales. \\
Mean function
& Constant bias term $\mu_0$. \\
Target normalization
& Objective values are standardized before surrogate fitting. \\
Input normalization
& Continuous inputs are internally normalized to $[0,1]^d$. \\
Feature generation scale
& LLM-generated feature code receives variables in the original search-space scale. \\
Feature standardization
& Accepted mechanism features are standardized on $X_{\mathrm{ref}}$. \\
Reference set size
& $N_{\mathrm{ref}}=5000$ input-only reference points. \\

\midrule
\multicolumn{2}{l}{\textit{\textbf{2. Surrogate Training}}} \\
Training objective
& Marginal likelihood of the joint mechanism-residual GP. \\
Optimizer
& Adam optimizer. \\
Optimization steps
& 1000 steps for surrogate fitting. \\
Learning rate
& $0.05$. \\

\midrule
\multicolumn{2}{l}{\textit{\textbf{3. Divergence-Aware Acquisition}}} \\
Acquisition function
& $\alpha_t(\mathbf{x})=\mu_f(\mathbf{x})+\sqrt{\beta_t}\sigma_f(\mathbf{x})+\lambda_tD_{\mathrm{KL},t}(\mathbf{x})$. \\
UCB parameter
& $\beta_t=2.0$ unless otherwise specified. \\
Initial KL weight
& $\lambda_0=0.05$. \\
KL weight schedule
& $\lambda_t=\lambda_0/t$. \\
Acquisition optimizer
& Multi-start gradient-based optimization with Adam. \\
Acquisition restarts
& 12 restarts. \\
Acquisition optimization steps
& 1000 Adam steps. \\
Acquisition learning rate
& $0.05$. \\


\midrule
\multicolumn{2}{l}{\textit{\textbf{4. Numerical Stability}}} \\
Covariance jitter
& Initial jitter $10^{-5}$ with adaptive increases if Cholesky decomposition fails. \\
Mechanism posterior jitter
& $10^{-5}$ for stabilizing the posterior covariance of $\theta$. \\
Posterior variance floor
& $10^{-8}$. \\
Feature standardization constant
& $\epsilon_{\phi}=10^{-8}$. \\

\end{longtable}
\end{center}

\subsection{LLM Configuration}
\label{subapp:llm_configuration}

In all main experiments, the LLM is used only for mechanism-feature generation and revision. It receives task descriptions, variable semantics, search ranges, historical observations, current best observations, and posterior diagnostics, and returns executable code for mechanistic basis functions. The LLM is not used to directly propose the next evaluation point, evaluate the objective function, rank candidate points, or modify the Bayesian surrogate and acquisition function. All candidate selection is performed by the mechanism-residual GP surrogate and the KL acquisition function.

Unless otherwise specified, LIMBO uses \texttt{Qwen3-32B} as the default LLM backbone in the main experiments. All LLM calls use the provider's default generation configuration. We do not tune decoding hyperparameters such as temperature, top-$p$, frequency penalty, presence penalty, maximum sampling randomness, or random seed for individual tasks. The same prompting protocol, code-output specification, validation checks, repair procedure, and fallback rule are used across all benchmarks and random seeds.

For the LLM backbone sensitivity study, we replace only the LLM backbone while keeping the rest of the LIMBO pipeline unchanged. In particular, the search spaces, objective functions, initial observations, evaluation budgets, surrogate model, acquisition function, feature validation, feature standardization, and prompts are kept fixed. Therefore, the sensitivity analysis isolates the effect of the LLM used for mechanism-feature generation rather than changes in the BO algorithm.

\section{Full Optimization Results}
\label{app:full_results}
The HPO and chemistry tasks are drawn from YAHPO Gym~\citep{pfisterer2022yahpo} and Olympus~\citep{hase2021olympus}, respectively. The compared baselines are GPBO~\citep{srinivas2009gaussian,balandat2020botorch}, HEBO~\citep{cowen2022hebo}, PFNs4BO~\citep{muller2023pfns4bo}, CAKE~\citep{suwandi2026adaptive}, LGBO~\citep{yuanunleashing}, and LMABO~\citep{ngo2026adaptive}.

This section provides the full best-so-far optimization curves for all benchmark tasks. The main text reports the final optimization results, while this appendix shows the complete optimization trajectories. All tasks are formulated as maximization problems. For objectives originally defined as minimization problems, we optimize their negated values; thus, higher best-so-far values indicate better optimization performance. All curves are averaged over five random seeds, and shaded regions denote one standard deviation. The full curves are consistent with the main results in the main text. LIMBO remains robust on synthetic benchmarks, where semantic information is limited, and achieves gains on HPO and chemistry tasks, where variable semantics and mechanistic context are more informative.

\begin{figure}[!ht]
    \centering
    \includegraphics[width=0.9\textwidth]{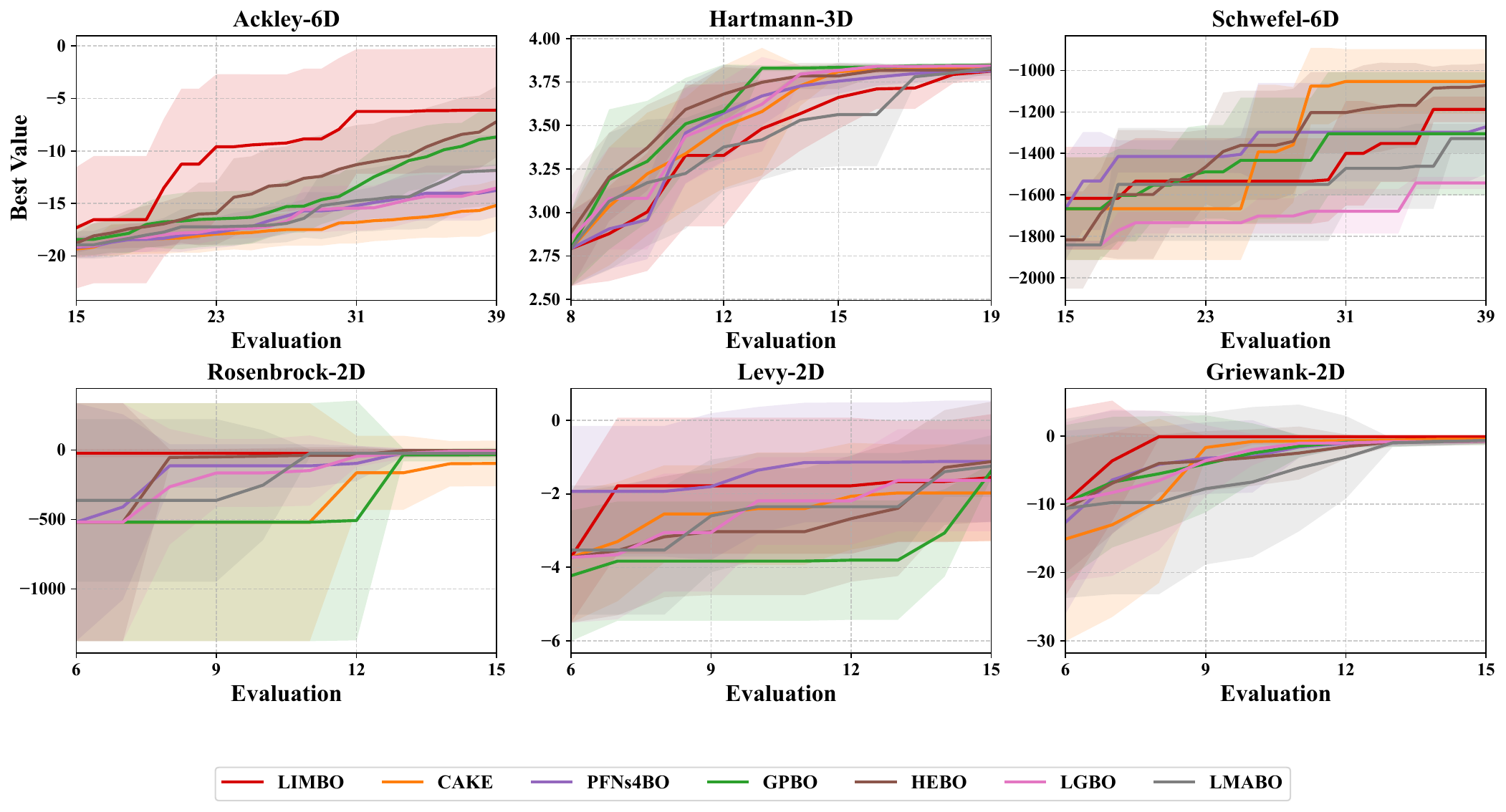}
    \caption{\textbf{Optimization curves on synthetic benchmarks.} Synthetic tasks contain little domain-specific semantic information and are mainly used to evaluate robustness when LLM-generated mechanisms are weak or partially misspecified. LIMBO remains competitive with other baselines across these tasks, showing that the mechanism-residual surrogate can maintain robust optimization performance even when the generated mechanisms offer only limited reliable guidance.}
    \label{fig:synthetic_convergence}
\end{figure}

\begin{figure}[!ht]
    \centering
    \includegraphics[width=0.9\textwidth]{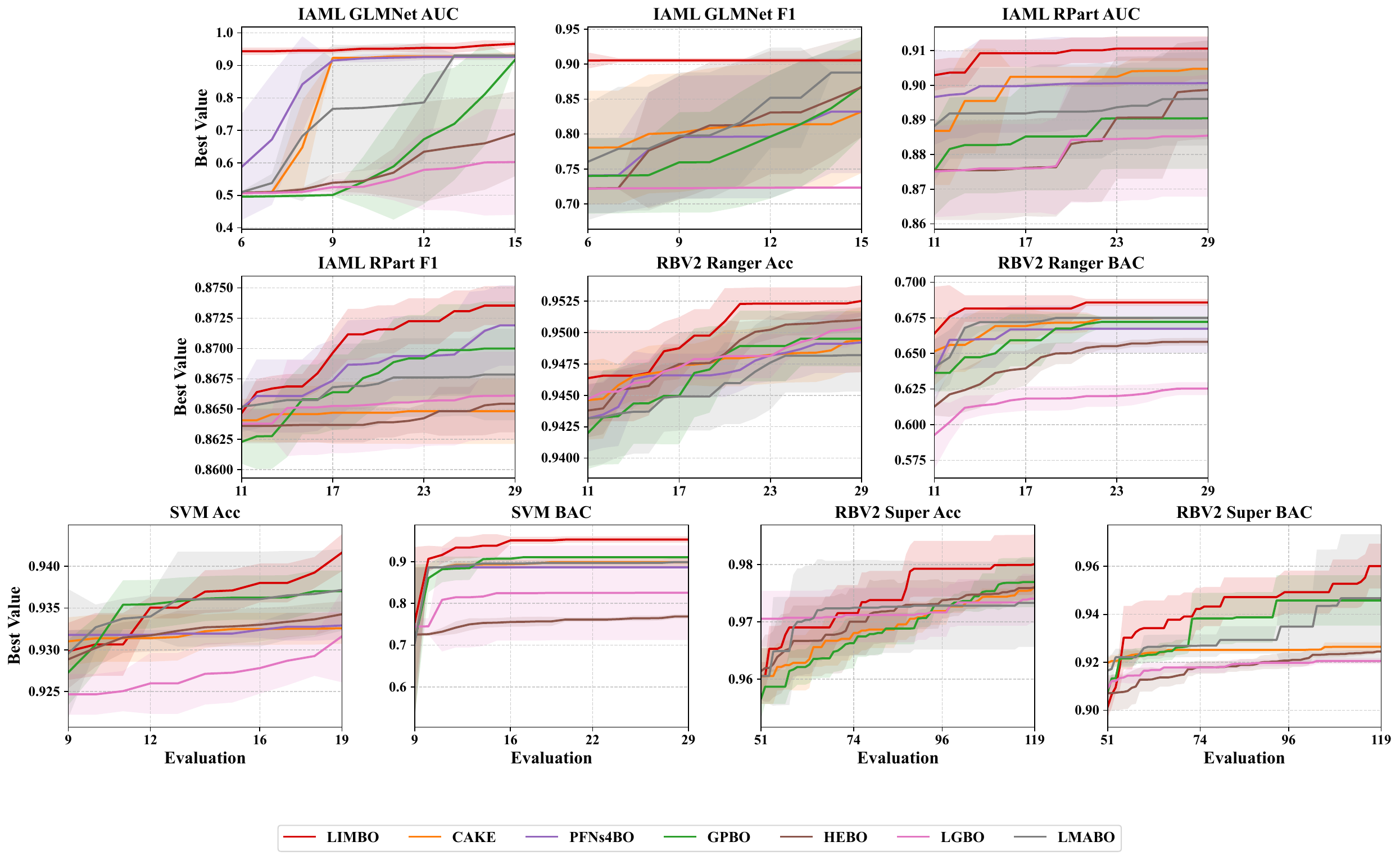}
    \caption{\textbf{Optimization curves on HPO benchmarks.} HPO tasks provide meaningful hyperparameter semantics, such as regularization and model capacity. LIMBO generally achieves stronger values with the same evaluation budget.}
    \label{fig:hpo_convergence}
\end{figure}

\begin{figure}[!ht]
    \centering
    \includegraphics[width=0.9\textwidth]{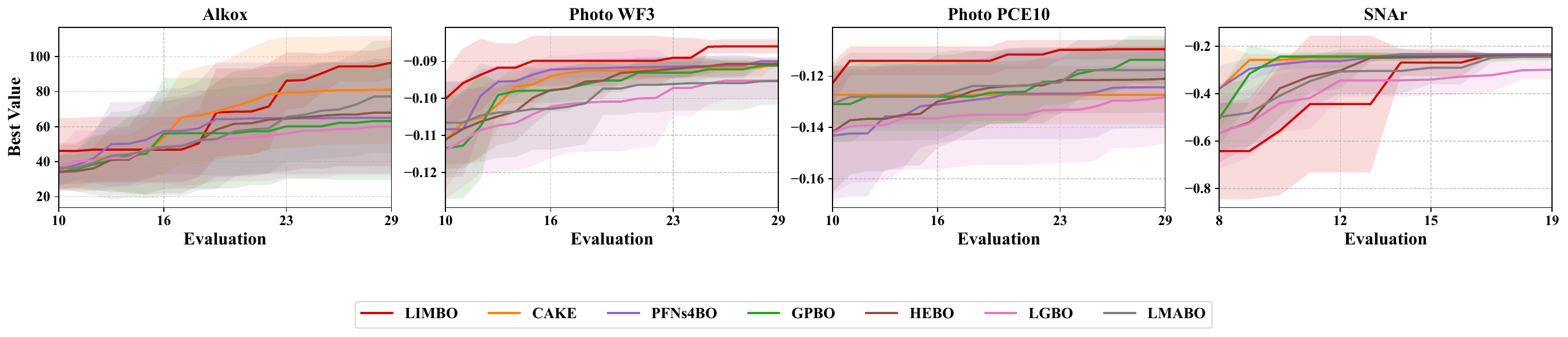}
    \caption{\textbf{Optimization curves on chemistry benchmarks.} Chemistry tasks contain variables with clear scientific meanings, such as temperature, residence time, and reagent ratio. LIMBO achieves competitive convergence behavior on chemistry tasks.}
    \label{fig:chemistry_convergence}
\end{figure}

\FloatBarrier
\section{Case Studies}
\label{app:case_studies}

This section presents representative case studies to illustrate how LIMBO uses LLM-generated mechanistic functions during optimization and how these features are revised in light of posterior evidence. We include a chemistry/materials task and a hyperparameter optimization task, each illustrated by one representative run. They provide a concrete view of LIMBO's internal mechanism-level behavior during individual optimization runs.\par

For each representative fit, we report posterior coefficient diagnostics for the mechanistic functions. Each coefficient is reported as $\theta=\mathrm{mean}\pm\mathrm{std}$, where the standard deviation is the posterior uncertainty of the corresponding mechanism coefficient. We also report the posterior signal-to-uncertainty ratio $z=|\mathbb{E}[\theta]|/\mathrm{Std}[\theta]$. A feature with $z\ge 2$ is marked as posterior-supported, while a feature with $z<2$ is marked as weak. The threshold $z=2$ is used as a descriptive rule of thumb: under an approximately Gaussian posterior for the mechanism coefficient, $|\mathbb{E}[\theta]|\ge 2\,\mathrm{Std}[\theta]$ indicates that the corresponding approximate two-sided 95\% posterior credible interval does not include zero. This $z$-score measures whether a mechanism coefficient is distinguishable from posterior uncertainty within the same mechanism-residual surrogate fit. Some generated functions include clipping or maximum, which make the corresponding feature maps piecewise smooth and almost-everywhere differentiable rather than globally smooth; in our implementation, this is compatible with acquisition optimization because candidate search uses autograd gradients away from measure-zero non-differentiable sets, while PyTorch provides subgradients at such points.

\textbf{HPO case study.}
We first inspect the \texttt{iaml\_rpart\_f1} task as a representative hyperparameter optimization example. This task has four input variables: the decision-tree complexity parameter, maximum tree depth, minimum bucket size, and minimum split size. We denote them by $cp$, $d$, $b$, and $s$, respectively. Table~\ref{tab:rpart_feature_revision_semantic} summarizes the feature families generated by LIMBO over the course of optimization. The initial feature set contains broad HPO descriptors, including pruning-strength terms, depth-related terms, pruning-depth interactions, and node-size constraints. As posterior evidence accumulates, LIMBO progressively rewrites these generic descriptors into a more localized mechanistic hypothesis: the high-performing region is primarily governed by a pruning-complexity structure. In contrast, depth and node-size descriptors are downweighted; the posterior weakly supports them.

\begin{center}
\small
\renewcommand{\arraystretch}{1.16}
\renewcommand{\tabularxcolumn}[1]{m{#1}}
\begin{longtable}{
    p{0.48\textwidth}
    p{0.40\textwidth}
}
\caption{
Posterior revision of LLM-generated mechanistic functions for one representative run of the \texttt{iaml\_rpart\_f1} task.
}
\label{tab:rpart_feature_revision_semantic}
\\
\toprule
\makecell[c]{Feature\\function}
&
\makecell[c]{Posterior\\diagnostics}
\\
\midrule
\endfirsthead
\caption[]{
Posterior revision of LLM-generated mechanistic functions for one representative run of the \texttt{iaml\_rpart\_f1} task (continued).
}
\\
\toprule
\makecell[c]{Feature\\function}
&
\makecell[c]{Posterior\\diagnostics}
\\
\midrule
\endhead
\midrule
\multicolumn{2}{r}{\textit{Continued on next page}} \\
\endfoot
\bottomrule
\endlastfoot
\multicolumn{2}{p{0.90\textwidth}}{\textit{10 observations (initial).} The initial features encode broad HPO priors, including pruning strength, tree depth, pruning--depth interaction, and node-size constraints. Posterior support is distributed across multiple descriptors rather than concentrated on a single pruning-complexity hypothesis.} \\
\midrule
$d(1-cp)$
&
$\theta=+1.0646\pm0.1782$, $z=5.97$ (supported)
\\
$d$
&
$\theta=-0.7487\pm0.1449$, $z=5.17$ (supported)
\\
$\log(cp+10^{-8})$
&
$\theta=+0.5398\pm0.1011$, $z=5.34$ (supported)
\\
$s/(b+10^{-8})$
&
$\theta=+0.5197\pm0.1439$, $z=3.61$ (supported)
\\
\midrule
\multicolumn{2}{p{0.90\textwidth}}{\textit{13 observations.} Posterior evidence shifts the representation from broad structural descriptors toward pruning-related terms. The pruning parameter itself and nonlinear pruning-complement features receive strong posterior support, while depth remains supported as part of the revised HPO mechanism hypothesis.} \\
\midrule
$cp$
&
$\theta=-2.1288\pm0.1081$, $z=19.69$ (supported)
\\
$(1-cp)^2$
&
$\theta=-1.7956\pm0.1488$, $z=12.07$ (supported)
\\
$(1-cp)d$
&
$\theta=+0.4311\pm0.0866$, $z=4.98$ (supported)
\\
$d$
&
$\theta=-0.4031\pm0.0622$, $z=6.48$ (supported)
\\
\midrule
\multicolumn{2}{p{0.90\textwidth}}{\textit{16 observations.} The posterior localizes the mechanism toward a smooth pruning-threshold feature. In contrast, the independent depth descriptor and the effective node-size constraint become weak under the posterior.} \\
\midrule
$\left(1+\exp(15(cp-0.75))\right)^{-1}$
&
$\theta=+0.8478\pm0.0640$, $z=13.26$ (supported)
\\
$d$
&
$\theta=-0.0564\pm0.0771$, $z=0.73$ (weak)
\\
$\log(\max(s,2b)+1)$
&
$\theta=-0.0559\pm0.0725$, $z=0.77$ (weak)
\\
\midrule
\multicolumn{2}{p{0.90\textwidth}}{\textit{23 observations.} Posterior support becomes concentrated on a one-dimensional pruning-survival descriptor. More complex depth-modulated pruning terms and node-size descriptors are no longer strongly supported.} \\
\midrule
$1-cp$
&
$\theta=+0.6754\pm0.0921$, $z=7.34$ (supported)
\\
$d(1-cp)$
&
$\theta=+0.0236\pm0.0269$, $z=0.88$ (weak)
\\
$(1-cp)\log(d+1)$
&
$\theta=-0.0177\pm0.0479$, $z=0.37$ (weak)
\\
$\log(s+2b+1)$
&
$\theta=-0.0028\pm0.0068$, $z=0.42$ (weak)
\\
\midrule
\multicolumn{2}{p{0.90\textwidth}}{\textit{30 observations (final).} The final feature set compactly encodes the revised mechanism as a simple pruning-complexity hypothesis. Posterior support is concentrated on $(1-cp)^2$, while the remaining depth and node-size descriptors are weak.} \\
\midrule
$(1-cp)^2$
&
$\theta=+0.5092\pm0.1172$, $z=4.35$ (supported)
\\
$\log_{10}(\max(s,2b)+1)$
&
$\theta=-0.0084\pm0.0051$, $z=1.63$ (weak)
\\
$\log_{10}(cp+10^{-8})$
&
$\theta=+0.0057\pm0.0132$, $z=0.43$ (weak)
\\
$d$
&
$\theta=-0.0048\pm0.0213$, $z=0.22$ (weak)
\\
\end{longtable}
\end{center}

\textbf{Chemistry case study.}
We next inspect the \texttt{photo\_wf3} task as a representative chemistry example. This task optimizes the photostability of a four-component organic photovoltaic blend. We denote the four unnormalized blend coordinates by $m_1$, $m_2$, $m_3$, and $m_4$, corresponding to WF3, P3HT, PCBM, and oIDTBR, respectively. For normalized composition features, we denote the corresponding blend composition vector by $S=(s_1,s_2,s_3,s_4)$, where $s_i$ is the softmax-normalized fraction associated with component $m_i$.

Table~\ref{tab:photo_wf3_feature_revision_semantic} summarizes the feature families generated by LIMBO over the course of optimization. The initial feature set operates on the raw blend coordinates. As posterior evidence accumulates, LIMBO progressively rewrites these generic features into a more localized composition-based hypothesis involving relative component allocation, mixing entropy, concentration, compositional inequality, and pairwise interaction patterns.

\begin{center}
\small
\renewcommand{\arraystretch}{1.16}
\renewcommand{\tabularxcolumn}[1]{m{#1}}
\begin{longtable}{
    p{0.48\textwidth}
    p{0.40\textwidth}
}
\caption{
Posterior revision of LLM-generated mechanistic functions for one representative run of the \texttt{photo\_wf3} task.
}
\label{tab:photo_wf3_feature_revision_semantic}
\\
\toprule
\makecell[c]{Feature\\function}
&
\makecell[c]{Posterior\\diagnostics}
\\
\midrule
\endfirsthead
\caption[]{
Posterior revision of LLM-generated mechanistic functions for one representative run of the \texttt{photo\_wf3} task (continued).
}
\\
\toprule
\makecell[c]{Feature\\function}
&
\makecell[c]{Posterior\\diagnostics}
\\
\midrule
\endhead
\midrule
\multicolumn{2}{r}{\textit{Continued on next page}} \\
\endfoot
\bottomrule
\endlastfoot
\multicolumn{2}{p{0.90\textwidth}}{\textit{10 observations (initial).} The initial features encode broad priors in the raw blend-coordinate space. Posterior support is mainly assigned to a relative coordinate term involving P3HT ($m_2$), while additive and squared raw-coordinate terms remain weak.}  \\
\midrule
$m_2/\max(m_1+m_3+m_4,10^{-8})$
&
$\theta=-1.5297\pm0.4780$, $z=3.20$ (supported)
\\
$m_2+m_4$
&
$\theta=+0.5086\pm0.6519$, $z=0.78$ (weak)
\\
$\sum_{i=1}^{4}m_i^2$
&
$\theta=-0.2897\pm0.4804$, $z=0.60$ (weak)
\\
\midrule
\multicolumn{2}{p{0.90\textwidth}}{\textit{15 observations.} Posterior evidence shifts the representation from raw blend coordinates toward normalized composition fractions. Mixing entropy and the P3HT-to-oIDTBR ratio become supported, while the squared-fraction term remains weak.} \\
\midrule
$-\sum_i s_i\log s_i$
&
$\theta=+0.3789\pm0.1115$, $z=3.40$ (supported)
\\
$s_2/\max(|s_4|,10^{-8})$
&
$\theta=-0.2984\pm0.0862$, $z=3.46$ (supported)
\\
$s_2^2+s_4^2$
&
$\theta=+0.4841\pm0.5534$, $z=0.87$ (weak)
\\
\midrule
\multicolumn{2}{p{0.90\textwidth}}{\textit{20 observations.} The supported features form a composition-based family involving pairwise interaction, combined fraction, pairwise ratio, and compositional concentration. This revision describes relative allocation among blend components rather than isolated raw coordinates.} \\
\midrule
$s_2s_4$
&
$\theta=-0.6406\pm0.1204$, $z=5.32$ (supported)
\\
$s_2+s_4$
&
$\theta=+0.5866\pm0.2580$, $z=2.27$ (supported)
\\
$s_2/\max(s_4,10^{-8})$
&
$\theta=-0.4325\pm0.0703$, $z=6.15$ (supported)
\\
$\max_i s_i-\mathrm{mean}(S)$
&
$\theta=-0.2630\pm0.0739$, $z=3.56$ (supported)
\\
\midrule
\multicolumn{2}{p{0.90\textwidth}}{\textit{25 observations.} Posterior support remains concentrated on normalized composition features. Pairwise ratio, product, squared difference, and mixing entropy are all supported, indicating a consistent composition-based representation.} \\
\midrule
$s_2/(s_4+10^{-8})$
&
$\theta=-0.3720\pm0.0623$, $z=5.97$ (supported)
\\
$s_2s_4$
&
$\theta=-0.6589\pm0.2555$, $z=2.58$ (supported)
\\
$(s_2-s_4)^2$
&
$\theta=-0.4501\pm0.1785$, $z=2.52$ (supported)
\\
$-\sum_i s_i\log s_i$
&
$\theta=+0.1188\pm0.0516$, $z=2.31$ (supported)
\\
\midrule
\multicolumn{2}{p{0.90\textwidth}}{\textit{30 observations (final).} The final feature set compactly encodes the revised mechanism as a composition-based hypothesis. Posterior support is assigned to compositional inequality, the P3HT-to-oIDTBR ratio, inverse PCBM fraction, and P3HT--oIDTBR interaction, while the squared-difference term is weak.} \\
\midrule
$\frac{1}{4}\sum_{1\le i<j\le 4}|s_i-s_j|$
&
$\theta=+0.6820\pm0.1297$, $z=5.26$ (supported)
\\
$s_2/\max(|s_4|,10^{-8})$
&
$\theta=-0.4554\pm0.0507$, $z=8.97$ (supported)
\\
$(s_3+10^{-8})^{-1}$
&
$\theta=-0.2245\pm0.0688$, $z=3.26$ (supported)
\\
$s_2s_4$
&
$\theta=-0.1938\pm0.0703$, $z=2.76$ (supported)
\\
$(s_2-s_4)^2$
&
$\theta=-0.0284\pm0.0397$, $z=0.72$ (weak)
\\
\end{longtable}
\end{center}

These examples support the intended role of LIMBO's mechanism branch: LLM-generated mechanisms are treated as soft, posterior-calibrated hypotheses rather than fixed priors or verified physical mechanisms.

\section{Ablation Studies}
\label{app:ablations}

This section presents component ablation studies that correspond to the analysis. The goal is to examine whether LIMBO's performance comes merely from adding LLM-generated mechanistic functions, or from treating these features as adaptive hypotheses that can be tested, corrected, and revised during optimization. All variants use the same search spaces, initial observations, evaluation budgets, and random seeds as the main experiments. We compare Full LIMBO with three ablation variants:
\begin{itemize}
    \item \textbf{Full LIMBO.} Uses LLM-generated mechanistic functions, iterative feature revision, the joint mechanism-residual GP surrogate, and the KL-augmented UCB acquisition function.
    \item \textbf{w/o KL guidance.} Removes the KL discrepancy term from the acquisition function by setting $\lambda_t=0$, while still allowing the LLM-generated mechanism features to be revised after new observations.
    \item \textbf{Fixed mechanism features.} Generates mechanism features only once at initialization and keeps them fixed throughout optimization, while retaining the KL discrepancy term in the acquisition function.
    \item \textbf{Fixed mechanism features w/o KL guidance.} Removes both iterative mechanism revision and KL guidance. This variant uses only the initial mechanism feature bundle and applies standard UCB on the joint mechanism-residual surrogate.
\end{itemize}

These variants isolate the contributions of LIMBO's two adaptive components. Comparing \textbf{Full LIMBO} with \textbf{w/o KL guidance} evaluates whether the KL-based discrepancy term helps select points where the mechanism-only posterior and the full posterior disagree. Comparing \textbf{Full LIMBO} with \textbf{Fixed mechanism features} evaluates whether revising the LLM-generated features with newly collected observations improves optimization. The final variant, \textbf{Fixed mechanism features w/o KL guidance}, tests whether a one-shot static feature map is sufficient when both posterior-disagreement sampling and iterative mechanism revision are removed. \cref{tab:ablation_results} summarizes the overall ablation results across the evaluated tasks. The results suggest that LIMBO's performance improvement stems from its complete adaptive framework rather than any single component.

\begin{table}[!h]
\centering
\caption{Ablation results on real-world benchmarks. We report the mean $\pm$ standard deviation over five random seeds. Higher is better.}
\label{tab:ablation_results}
\small
\renewcommand{\arraystretch}{1.12}
\begin{tabular}{lcccc}
\toprule
Task
&
\makecell[c]{Full\\LIMBO}
&
\makecell[c]{w/o KL\\guidance}
&
\makecell[c]{Fixed\\mech.}
&
\makecell[c]{Fixed mech.\\w/o KL}
\\
\midrule
iaml\_glmnet\_auc
& \textbf{0.9664} $\pm$ 0.0042
& 0.9641 $\pm$ 0.0046
& 0.9626 $\pm$ 0.0051
& 0.9630 $\pm$ 0.0049
\\
iaml\_glmnet\_f1
& \textbf{0.9055} $\pm$ 0.0002
& 0.9042 $\pm$ 0.0007
& 0.9045 $\pm$ 0.0010
& 0.9047 $\pm$ 0.0009
\\
iaml\_rpart\_auc
& \textbf{0.9106} $\pm$ 0.0036
& 0.9083 $\pm$ 0.0045
& 0.9059 $\pm$ 0.0058
& 0.9067 $\pm$ 0.0052
\\
iaml\_rpart\_f1
& \textbf{0.8735} $\pm$ 0.0016
& 0.8722 $\pm$ 0.0055
& 0.8719 $\pm$ 0.0059
& 0.8723 $\pm$ 0.0057
\\
rbv2\_ranger\_acc
& \textbf{0.9525} $\pm$ 0.0012
& 0.9508 $\pm$ 0.0016
& 0.9506 $\pm$ 0.0018
& 0.9503 $\pm$ 0.0015
\\
rbv2\_ranger\_bac
& \textbf{0.6858} $\pm$ 0.0025
& 0.6812 $\pm$ 0.0058
& 0.6778 $\pm$ 0.0084
& 0.6786 $\pm$ 0.0079
\\
svm\_acc
& \textbf{0.9416} $\pm$ 0.0022
& 0.9368 $\pm$ 0.0065
& 0.9327 $\pm$ 0.0108
& 0.9339 $\pm$ 0.0097
\\
svm\_bac
& \textbf{0.9527} $\pm$ 0.0074
& 0.9497 $\pm$ 0.0087
& 0.9451 $\pm$ 0.0126
& 0.9462 $\pm$ 0.0118
\\
rbv2\_super\_acc
& \textbf{0.9801} $\pm$ 0.0052
& 0.9702 $\pm$ 0.0025
& 0.9751 $\pm$ 0.0092
& 0.9632 $\pm$ 0.0118
\\
rbv2\_super\_bac
& \textbf{0.9607} $\pm$ 0.0093
& 0.9423 $\pm$ 0.0120
& 0.9537 $\pm$ 0.0082
& 0.9467 $\pm$ 0.0092
\\
\midrule
alkox
& \textbf{96.5844} $\pm$ 9.0654
& 93.8065 $\pm$ 11.8427
& 89.7342 $\pm$ 16.9185
& 90.5128 $\pm$ 15.8741
\\
snar
& \textbf{-0.2354} $\pm$ 0.0024
& -0.2362 $\pm$ 0.0028
& -0.2387 $\pm$ 0.0054
& -0.2381 $\pm$ 0.0049
\\
photo\_wf3
& \textbf{-0.0860} $\pm$ 0.0019
& -0.0880 $\pm$ 0.0028
& -0.0896 $\pm$ 0.0041
& -0.0892 $\pm$ 0.0039
\\
photo\_pce10
& \textbf{-0.1095} $\pm$ 0.0038
& -0.1115 $\pm$ 0.0082
& -0.1140 $\pm$ 0.0106
& -0.1134 $\pm$ 0.0101
\\
\bottomrule
\end{tabular}
\end{table}

\section{Sensitivity Analysis}
\label{app:sensitivity}

This section provides additional sensitivity analysis for LIMBO. We evaluate two practical factors: the initial KL weight $\lambda_0$ in the divergence-aware acquisition function, and the choice of LLM for generating mechanism features. All settings follow the main experimental protocol, and all variants use the same search spaces, initial observations, evaluation budgets, and random seeds as the main experiments.

\textbf{Sensitivity to the Initial KL Weight.}
\label{subapp:lambda_sensitivity}
The initial KL weight $\lambda_0$ controls the strength of the mechanism-discrepancy term in the acquisition function:
\begin{equation}
    \alpha_t(\mathbf{x})
    =
    \mu_f(\mathbf{x})
    +
    \sqrt{\beta_t}\sigma_f(\mathbf{x})
    +
    \lambda_tD_{\mathrm{KL},t}(\mathbf{x}),
    \qquad
    \lambda_t=\frac{\lambda_0}{t}.
\end{equation}
A small $\lambda_0$ makes LIMBO closer to standard UCB on the joint mechanism-residual surrogate, while a large $\lambda_0$ encourages more aggressive sampling in regions where the mechanism-only posterior and the full posterior disagree. We evaluate several values of $\lambda_0$ and use $\lambda_0=0.05$ as the default setting in the main experiments.

\begin{table}[!h]
\centering
\caption{Sensitivity analysis of the initial KL weight $\lambda_0$. We report the mean $\pm$ standard deviation over five random seeds. Higher is better.}
\label{tab:lambda_sensitivity}
\small
\renewcommand{\arraystretch}{1.12}
\begin{tabular}{lccccc}
\toprule
Task
&
\makecell[c]{$\lambda_0=0.01$}
&
\makecell[c]{$\lambda_0=0.02$}
&
\makecell[c]{$\lambda_0=0.05$}
&
\makecell[c]{$\lambda_0=0.10$}
&
\makecell[c]{$\lambda_0=0.20$}
\\
\midrule
iaml\_glmnet\_auc
& 0.9632 $\pm$ 0.0050
& \textbf{0.9671} $\pm$ 0.0045
& {0.9664} $\pm$ 0.0042
& 0.9558 $\pm$ 0.0044
& 0.9519 $\pm$ 0.0056
\\
iaml\_glmnet\_f1
& 0.9046 $\pm$ 0.0010
& 0.9052 $\pm$ 0.0006
& \textbf{0.9055} $\pm$ 0.0002
& 0.9053 $\pm$ 0.0005
& 0.9041 $\pm$ 0.0014
\\
iaml\_rpart\_auc
& 0.9056 $\pm$ 0.0062
& 0.9091 $\pm$ 0.0049
& \textbf{0.9106} $\pm$ 0.0036
& 0.9098 $\pm$ 0.0045
& 0.9043 $\pm$ 0.0071
\\
iaml\_rpart\_f1
& 0.8712 $\pm$ 0.0061
& 0.8729 $\pm$ 0.0055
& 0.8735 $\pm$ 0.0016
& \textbf{0.8738} $\pm$ 0.0034
& 0.8705 $\pm$ 0.0066
\\
rbv2\_ranger\_acc
& 0.9500 $\pm$ 0.0020
& \textbf{0.9529} $\pm$ 0.0014
& 0.9525 $\pm$ 0.0012
& 0.9511 $\pm$ 0.0015
& 0.9495 $\pm$ 0.0023
\\
rbv2\_ranger\_bac
& 0.6776 $\pm$ 0.0082
& 0.6825 $\pm$ 0.0047
& \textbf{0.6858} $\pm$ 0.0025
& 0.6819 $\pm$ 0.0052
& 0.6748 $\pm$ 0.0101
\\
svm\_acc
& 0.9331 $\pm$ 0.0096
& 0.9377 $\pm$ 0.0059
& \textbf{0.9416} $\pm$ 0.0022
& 0.9384 $\pm$ 0.0054
& 0.9308 $\pm$ 0.0118
\\
svm\_bac
& 0.9462 $\pm$ 0.0115
& 0.9508 $\pm$ 0.0081
& \textbf{0.9527} $\pm$ 0.0074
& 0.9514 $\pm$ 0.0080
& 0.9435 $\pm$ 0.0136
\\
rbv2\_super\_acc
& 0.9773 $\pm$ 0.0068
& \textbf{0.9809} $\pm$ 0.0058
& {0.9801} $\pm$ 0.0052
& 0.9795 $\pm$ 0.0056
& 0.9758 $\pm$ 0.0079
\\
rbv2\_super\_bac
& 0.9548 $\pm$ 0.0118
& 0.9582 $\pm$ 0.0102
& {0.9607} $\pm$ 0.0093
& \textbf{0.9616} $\pm$ 0.0098
& 0.9523 $\pm$ 0.0135
\\
\midrule
alkox
& 90.8427 $\pm$ 15.9364
& 94.9173 $\pm$ 10.8842
& \textbf{96.5844} $\pm$ 9.0654
& 95.7316 $\pm$ 10.2487
& 88.6041 $\pm$ 18.2765
\\
snar
& -0.2370 $\pm$ 0.0037
& \textbf{-0.2352} $\pm$ 0.0025
& -0.2354 $\pm$ 0.0024
& -0.2356 $\pm$ 0.0027
& -0.2390 $\pm$ 0.0062
\\
photo\_wf3
& -0.0890 $\pm$ 0.0036
& -0.0875 $\pm$ 0.0027
& -0.0860 $\pm$ 0.0019
& \textbf{-0.0857} $\pm$ 0.0025
& -0.0907 $\pm$ 0.0048
\\
photo\_pce10
& -0.1132 $\pm$ 0.0093
& -0.1111 $\pm$ 0.0080
& \textbf{-0.1095} $\pm$ 0.0038
& -0.1106 $\pm$ 0.0079
& -0.1155 $\pm$ 0.0114
\\
\bottomrule
\end{tabular}
\end{table}

\cref{tab:lambda_sensitivity} summarizes the sensitivity results for different values of $\lambda_0$. The results show that LIMBO is generally stable within a moderate range of $\lambda_0$. The default value $\lambda_0=0.05$ provides a balanced setting and is therefore used in the main experiments.

\textbf{Sensitivity to LLM.}
We also evaluate LIMBO's sensitivity to the LLM used to generate mechanism features. The LLM is responsible for proposing executable mechanistic basis functions, while the Bayesian surrogate and acquisition function remain unchanged. We compare \texttt{DeepSeek-v4-Flash}, \texttt{Qwen3-32B}, and \texttt{Qwen3-8B}, representing strong, medium, and small backbones, respectively. All are used with the thinking mode enabled. 

\begin{table}[!h]
\centering
\caption{Sensitivity analysis of different LLM backbones. We report the mean $\pm$ standard deviation over five random seeds. Higher is better.}
\label{tab:llm_backbone_sensitivity}
\small
\renewcommand{\arraystretch}{1.12}
\begin{tabular}{lccc}
\toprule
Task&
\makecell[c]{Strong LLM\\(\texttt{DeepSeek-v4-Flash})}
&
\makecell[c]{Medium LLM\\(\texttt{Qwen3-32B})}
&
\makecell[c]{Small LLM\\(\texttt{Qwen3-8B})}
\\
\midrule
iaml\_glmnet\_auc
& \textbf{0.9682} $\pm$ 0.0039
& 0.9664 $\pm$ 0.0042
& 0.9617 $\pm$ 0.0058
\\
iaml\_glmnet\_f1
& \textbf{0.9061} $\pm$ 0.0003
& 0.9055 $\pm$ 0.0002
& 0.9039 $\pm$ 0.0015
\\
iaml\_rpart\_auc
& \textbf{0.9120} $\pm$ 0.0042
& 0.9106 $\pm$ 0.0036
& 0.9048 $\pm$ 0.0069
\\
iaml\_rpart\_f1
& 0.8731 $\pm$ 0.0056
& \textbf{0.8735} $\pm$ 0.0016
& 0.8697 $\pm$ 0.0064
\\
rbv2\_ranger\_acc
& 0.9517 $\pm$ 0.0014
& \textbf{0.9525} $\pm$ 0.0012
& 0.9495 $\pm$ 0.0022
\\
rbv2\_ranger\_bac
& \textbf{0.6871} $\pm$ 0.0027
& 0.6858 $\pm$ 0.0025
& 0.6769 $\pm$ 0.0094
\\
svm\_acc
& \textbf{0.9426} $\pm$ 0.0041
& 0.9416 $\pm$ 0.0022
& 0.9318 $\pm$ 0.0115
\\
svm\_bac
& \textbf{0.9541} $\pm$ 0.0069
& 0.9527 $\pm$ 0.0074
& 0.9446 $\pm$ 0.0132
\\
rbv2\_super\_acc
& \textbf{0.9811} $\pm$ 0.0047
& 0.9801 $\pm$ 0.0052
& 0.9786 $\pm$ 0.0082
\\
rbv2\_super\_bac
& \textbf{0.9616} $\pm$ 0.0085
& 0.9607 $\pm$ 0.0093
& 0.9571 $\pm$ 0.0128
\\
\midrule
alkox
& \textbf{97.1267} $\pm$ 8.7341
& 96.5844 $\pm$ 9.0654
& 89.7426 $\pm$ 16.9053
\\
snar
& -0.2357 $\pm$ 0.0026
& \textbf{-0.2354} $\pm$ 0.0024
& -0.2391 $\pm$ 0.0059
\\
photo\_wf3
& \textbf{-0.0855} $\pm$ 0.0022
& -0.0860 $\pm$ 0.0019
& -0.0904 $\pm$ 0.0046
\\
photo\_pce10
& \textbf{-0.1093} $\pm$ 0.0072
& -0.1095 $\pm$ 0.0038
& -0.1141 $\pm$ 0.0107
\\
\bottomrule
\end{tabular}
\end{table}

\cref{tab:llm_backbone_sensitivity} summarizes the results under different LLMs. Stronger models generally provide more reliable and informative mechanistic functions, while smaller models tend to produce less stable feature code or less useful mechanistic hypotheses. Since the process involves code generation, models with lower parameter counts often require multiple attempts to produce correct code; therefore, we employ medium-sized models in all main experiments. Nevertheless, LIMBO retains the same validation, standardization, mechanism-residual modeling, and posterior-correction pipeline across all backbones. This design reduces reliance on a single LLM and allows the surrogate to downweight unsupported or inaccurate features.

\section{Computational Analysis}
\label{app:computational_analysis}

This section analyzes the computational overhead introduced by LIMBO relative to standard GP-based Bayesian optimization. Let $n$ denote the number of observations at the current BO round, $d$ the input dimension, $P$ the number of validated mechanistic functions, and $N_{\mathrm{ref}}$ the size of the reference set used for feature validation and standardization. Let $C_{\phi}$ denote the average cost of evaluating one mechanistic function on one input point. For acquisition optimization, let $B$ denote the number of candidate points evaluated in one batched acquisition call, and let $G$ denote the number of gradient steps in multi-start acquisition optimization. 

\textbf{Surrogate construction and fitting.}
For a standard exact GP with an ARD Mat\'ern or RBF kernel, constructing the covariance matrix costs $\mathcal{O}(n^2d)$, while Cholesky factorization of the $n\times n$ covariance matrix costs $\mathcal{O}(n^3)$ and requires $\mathcal{O}(n^2)$ memory. If the marginal likelihood is optimized for $H$ gradient steps, the dominant model-fitting cost is
\begin{equation}
    \mathcal{O}\left(H(n^2d+n^3)\right),
\end{equation}
which is typically dominated by the cubic Cholesky term.

LIMBO uses the joint mechanism-residual kernel
\begin{equation}
    K_f
    =
    \tilde{\Phi}\tilde{\Phi}^{\top}
    +
    K_{\psi}(X,X),
\end{equation}
where $\tilde{\Phi}\in\mathbb{R}^{n\times P}$ is the standardized mechanism feature matrix. Relative to standard GP-BO, LIMBO adds the cost of evaluating the mechanism features and forming the mechanism Gram matrix. Evaluating the mechanism features on the training inputs costs
\begin{equation}
    \mathcal{O}(nPC_{\phi}),
\end{equation}
and forming $\tilde{\Phi}\tilde{\Phi}^{\top}$ costs
\begin{equation}
    \mathcal{O}(n^2P).
\end{equation}
Thus, a conservative no-cache upper bound for LIMBO surrogate fitting is
\begin{equation}
    \mathcal{O}\left(
    H(n^2d+n^2P+nPC_{\phi}+n^3)
    \right).
\end{equation}
In practice, the mechanism feature matrix and the mechanism Gram matrix are fixed for a single BO round after feature validation and standardization. They can therefore be computed once and reused during marginal-likelihood optimization. With this standard caching, the additional mechanism-kernel construction cost is paid once per BO round:
\begin{equation}
    \mathcal{O}(nPC_{\phi}+n^2P).
\end{equation}

The repeated GP fitting steps preserve the same dominant exact-GP cost $\mathcal{O}(H(n^2d+n^3))$; therefore, LIMBO does not change the leading asymptotic cost of exact GP inference and adds only lower-order mechanism-specific dense matrix operations.
LIMBO also computes the posterior over the mechanism coefficients. Given the Cholesky factor of
$K_f+\sigma_n^2 I_n$, the terms $K_f^{-1}\tilde{\Phi}$ and $\tilde{\Phi}^{\top}K_f^{-1}\tilde{\Phi}$ are computed by triangular solves rather than by explicit matrix inversion. This costs
\begin{equation}
    \mathcal{O}(n^2P+nP^2),
\end{equation}
with an additional optional $\mathcal{O}(P^3)$ cost if a dense $P\times P$ posterior covariance is factorized for numerical stabilization. Since $P$ is small in our setting, typically on the order of the input dimension, this cost is of lower order than that of the exact GP Cholesky factorization.

\textbf{Acquisition evaluation and optimization.}
LIMBO's acquisition function requires both the full posterior
$Q_{\mathbf{x}}=\mathcal{N}(\mu_f(\mathbf{x}),\sigma_f^2(\mathbf{x}))$
and the mechanism-only posterior
$P_{\mathbf{x}}^{\mathrm{mech}}=\mathcal{N}(\mu_{\mathrm{mech}}(\mathbf{x}),\sigma_{\mathrm{mech}}^2(\mathbf{x}))$.
The KL term is the closed-form KL divergence between these two scalar Gaussian predictive distributions at the same candidate point. Therefore, once the predictive means and variances are available, computing the KL value itself costs only $\mathcal{O}(1)$ per candidate. The dominant acquisition cost is the cost of computing the predictive moments. For a batch of $B$ candidate points, the standard exact GP posterior evaluation costs
\begin{equation}
    \mathcal{O}(nBd+n^2B),
\end{equation}
where $nBd$ comes from constructing cross-kernel values and $n^2B$ comes from triangular solves for posterior variances. LIMBO adds three terms. First, evaluating the mechanistic functions on the candidate batch costs $\mathcal{O}(BPC_{\phi})$. Second, constructing the mechanism cross-kernel $\tilde{\Phi}\tilde{\Phi}_*^{\top}$ costs $\mathcal{O}(nBP)$. Third, evaluating the mechanism-only posterior costs $\mathcal{O}(BP)$ for the mean and $\mathcal{O}(BP^2)$ for the variance when the coefficient posterior covariance is dense. Thus, one batched LIMBO acquisition evaluation costs
\begin{equation}
\begin{aligned}
    T_{\mathrm{acq}}^{\mathrm{LIMBO}}(B)
    =
    \mathcal{O}\big(
    nBd+n^2B
    +
    BPC_{\phi}
    +
    nBP
    +
    BP^2
    \big).
\end{aligned}
\end{equation}
Compared with standard GP-UCB, the additional acquisition-evaluation overhead is therefore
\begin{equation}
    \mathcal{O}\big(BPC_{\phi}+nBP+BP^2\big).
\end{equation}

When the acquisition function is optimized with $G$ gradient steps over $B$ parallel restarts, the arithmetic cost is
$
    \mathcal{O}\left(
    G\,
    T_{\mathrm{acq}}^{\mathrm{LIMBO}}(B)
    \right),
$
up to a constant factor for automatic differentiation. The dimensionality $d$ mainly affects the residual-kernel construction and the geometry of acquisition optimization; the KL discrepancy depends only on scalar predictive moments and the $P$-dimensional mechanism-feature representation.

\begin{figure}[!t]
    \centering
    \includegraphics[width=0.85\textwidth]{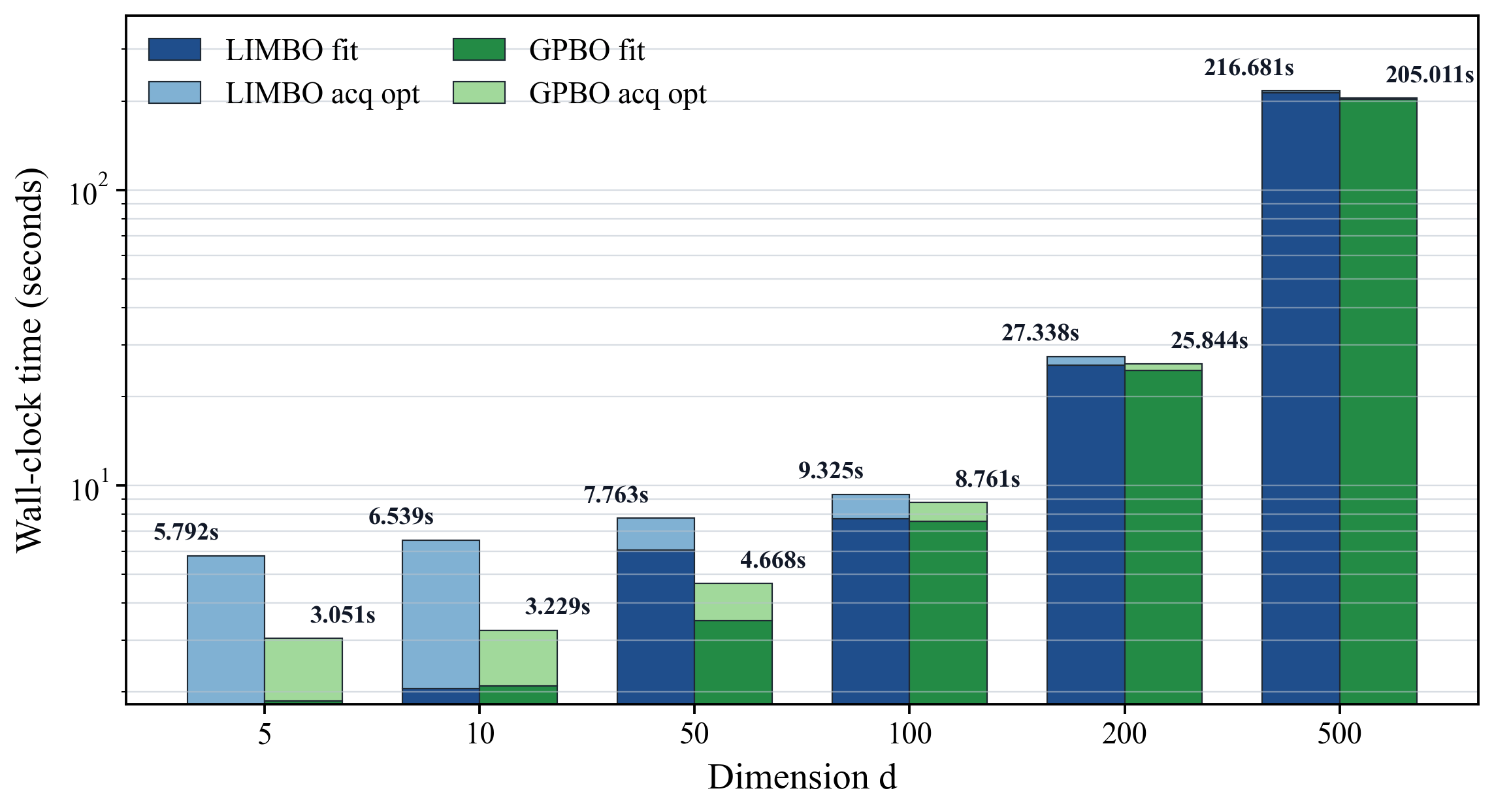}
    \caption{
    \textbf{Wall-clock time comparison.}
    Breakdown of a single-step computation time, including model fitting and acquisition optimization, across varying dimensions on a single GPU. For each dimension, models are conditioned on $n=5d$ initial observations, followed by fixed-budget parameter fitting and acquisition optimization.
    Although LIMBO tracks richer posterior structure and involves additional covariance-matrix operations compared with standard GPBO, its runtime overhead remains limited. More importantly, thanks to modern GPU acceleration, the relative runtime overhead of LIMBO over GPBO generally decreases with increasing dimensionality, indicating that the added computation scales favorably in high dimensions. This shows that LIMBO improves the modeling capability without introducing a substantially higher computational burden, and the resulting single-step optimization cost remains practical for real-world experimental scenarios.
    }
    \label{fig:runtime_analysis}
\end{figure}

\textbf{Empirical wall-clock analysis.}
As shown in \cref{fig:runtime_analysis}, LIMBO introduces only a minor wall-clock overhead compared to standard GPBO. Crucially, this auxiliary computation requires no additional black-box evaluations; the slight extra time is used to select more promising query points, making it highly acceptable in expensive evaluation settings. In practical scientific discovery or deep learning HPO tasks, a single physical experiment or model training run can take hours or even days. Against this backdrop, the second-level overhead introduced by iterative LLM API calls and local code validation is entirely negligible, as avoiding even a single suboptimal query yields substantial overall time savings.

\end{document}